\documentclass[lettersize,journal,twocolumn]{IEEEtran}
\usepackage{amsmath,amsfonts, amssymb}
\usepackage{algorithmic}
\usepackage{algorithm}
\usepackage{array}
\usepackage[caption=false,font=footnotesize,labelfont=rm,textfont=rm]{subfig}
\usepackage{textcomp}
\usepackage{stfloats}
\usepackage{url}
\usepackage{verbatim}
\usepackage{graphicx}
\usepackage{cite}
\usepackage{booktabs}
\usepackage{multirow}

\usepackage[colorlinks=true, allcolors=blue]{hyperref}

\newcommand{\cosinesim}[3]{s_{#1}(#2, #3)}
\newcommand{\groupfrod}{\mathcal{L}_{FROD}^G}
\newcommand{\thenoise}{supporting region variation\ }
\newcommand{\thenoisesimple}{SRV}
\begin{document}

\title{Keypoint Matching on Multispectral Images with Rotation Equivariant Feature Representation}

\author{Heming Chang, Tao Zhu, Yong Li, Guohan Zhang, Bohan Li
        % <-this % stops a space
\thanks{Manuscript received XX XX, XXXX; revised XX XX, XXXX.}}%April 19, 2021; revised August 16, 2021.}}

\markboth{IEEE TRANSACTIONS ON IMAGE PROCESSING,~Vol.~XX, No.~X, XX~XXXX} %,~Vol.~14, No.~8, August~2021}%
{Chang \MakeLowercase{\textit{et al.}}: Keypoint Matching on Multispectral Images with Rotation Equivariant Feature}

\IEEEpubid{0000--0000/00\$00.00~\copyright~2021 IEEE}

\maketitle

\begin{abstract}
This paper proposes an approach to learning rotation equivariant features and constructing 
rotation invariant feature descriptors for building keypoint matches. 
In recent years, a variety of deep-learning based methods have been proposed
to achieve robust keypoint matching on multispectral images.
However, they mostly do not model the rotation invariance of feature representation 
and perform poorly on image pairs undergoing large rotation change.
In this paper, we propose an approach, Rotation-equivariance based Feature Representation (ReFR),
to construct rotation invariant descriptors for multispectral images. 
The ReFR approach is composed of three major parts: 
1) a joint detection and description network architecture, ReFR-Net; 
2) a Rotation-equivariance Magnifying (ReM) loss; and 
3) a Quantized Global Orientation Estimation (QGOE) scheme. 
In ReFR-Net, we employed E(2)-CNNs in a spectral-adaptive architecture
to jointly learn rotation equivariant feature representation and detect keypoints on multispectral images.
The ReM loss introduces an extra rotated image sample during training and 
applies separate constraints to individual sub-features of the rotation equivariant features. 
It 
enhances the distinctiveness and equivariance of the learned features 
and reduces the influence of \thenoise (\thenoisesimple) noise caused by the change in
the sampling area when the image is rotated. 
The QGOE scheme estimates the global rotation change 
from the coarse descriptor matching and converts the descriptors to be 
rotation invariant. 
% The ReFR approach can effectively generate rotation invariant descriptors and detect
% keypoints for multispectral images. 
Experiments demonstrate that the proposed ReFR achieved state-of-the-art performance
for most rotation angles on multiple datasets.
The code is available at https://github.com/TAJCMBK/ReFR.

\end{abstract}

\begin{IEEEkeywords}
Multispectral images, rotation equivariant features, rotation invariant descriptors, keypoint matching.
\end{IEEEkeywords}

\section{Introduction}

\IEEEPARstart{M}{ultispectral}
% Multispectral 
images have been widely used in various applications. 
During the process of 
imaging, the images across multiple spectra may undergo a large view change, 
and hence effectively 
utilizing the multispectral images firstly needs to geometrically align them. 
Among the aligning methods is an important category of feature matching methods 
that typically construct the description vectors (descriptors) for keypoints 
and then build keypoint matches with the descriptors. 
To achieve a high correct rate of keypoint matches, 
the constructed description ought to be both invariant to geometric transformation and 
robust against spectral change. 

In general, the two images may have both scale and rotation change. The scale change 
was usually addressed with the feature pyramids, 
while the rotation change on multispectral images remains to be challenging. 
Consequently, this work is focused on the extraction of rotation invariant features
which are also robust against spectral change. 

\IEEEpubidadjcol
In the past, various methods have been proposed aiming to
construct feature description that is invariant to spectral change
and/or the view change. These methods roughly include two categories. 
One category can extract rotation invariant 
feature, including hand-crafted methods \cite{sift,surf,orb} and 
deep learning methods \cite{relf}. 
These methods perform well on visible images, but on multispectral images their 
performance decreases significantly. 
The other category, e.g., the ReDFeat \cite{ReDFeat}, can effectively deal with the spectral change,  
but they lack sufficient rotation invariance to account for the geometric transformation
between images. 

To construct the rotation invariant feature which is also robust against spectral change, 
RIFT2 \cite{rift2_2023} was proposed. 
It significantly boosted the performance over the traditional methods such as \cite{sift, surf, orb}, 
but its performance was still limited by the representation ability of the hand-crafted features.
Observing this, this work studies how to 
construct the features which are invariant to both rotation and spectral change, 
and we propose an approach, rotation-equivariance based feature representation (ReFR). 
The ReFR approach comprises a network architecture ReFR-Net, 
a rotation-equivariance magnifying (ReM) loss function, and a QGOE scheme. 
In ReFR-Net, we employ a two-branch architecture (also see ReDFeat \cite{ReDFeat}), 
each of which contains an adapter to filter out the spectrum-specific information 
for preserving the common information that is to be encoded by a shared encoder.
To make the feature representation 
equivariant to rotation, we employ E(2)-CNNs \cite{e2cnn} in both the adapters and the shared encoder. 
To allow for ReFR-Net to detect keypoints repeatable under rotation, 
we attach a head structure after the backbone structure by following \cite{ReDFeat}
and design a directional pooling scheme to select
the correspondent directional sub-features across images for detecting keypoints. 

The ReFR-Net generates a group of directional sub-features.
In order to finely train the ReFR-Net, 
we propose a rotation-equivariance magnifying (ReM) loss 
that separately puts constraints on the individual sub-features, 
and also introduce a rotated test image sample 
to enhance the rotation equivariance
by constraining the correspondent directional sub-features to be close.
After obtaining the rotation equivariant features, 
we design a quantized global orientation estimation (QGOE) scheme 
for estimating the global relative orientation of the input images 
to convert the rotation equivariant features to rotation invariant descriptors.

% In addition, the ReM loss can help reduce the effect of the \thenoise (\thenoisesimple) noise 
% caused by the change of the sampling area of the convolution kernels when the images are rotated 
% (see \ref{subsubsec:rem}).

% The estimation includes the coarse and fine steps. In the coarse step, 
% we followed \cite{relf} to rearrange the rotation equivariant features
% through per-descriptor dominant orientation estimation. 
% Then, the coarse matches are built by using the rearranged descriptors,
% and a probability analysis is conducted on the built coarse matches 
% to estimate the global relative orientation. It will 
% serve as the dominant orientation used to align the descriptors, 
% making them rotation invariant for building fine matches. 

% instead of being extracted together with the descriptors in an end-to-end manner, 
% keypoints were extracted by the external detectors prior to feature description, 
% and consequently may encounter the problem of lower keypoint repeatability across spectra. 

\begin{figure*}[htbp]
\centering
\includegraphics[width=0.95\textwidth]{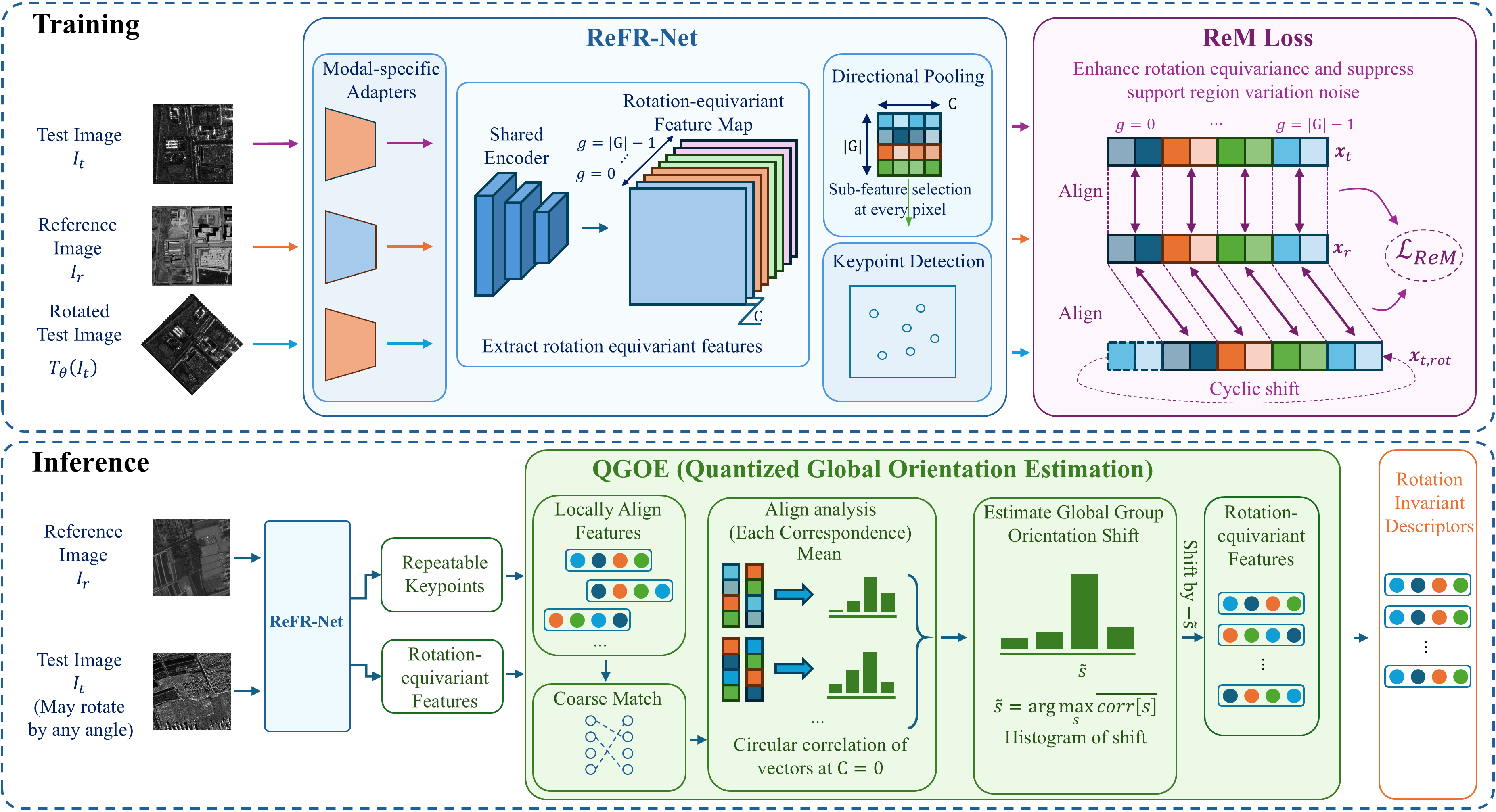}
\caption{The proposed ReFR consists of ReFR-Net, ReM loss, and QGOE scheme. 
ReFR-Net employs rotation equivariant structure in its modal-adaptive backbone,
and extracts rotation equivariant features for constructing descriptors.
With the integration of a detector, 
ReFR-Net can also effectively detect repeatable keypoints.
To constrain ReFR-Net to better learn rotation equivariant features, 
we propose a ReM loss which separately aligns sub-features along individual 
group orientations; 
and further introduce a rotated test image for suppressing the \thenoise noise. 
To convert the rotation equivariant features to rotation descriptors,
we design a Quantized Global Orientation Estimation (QGOE) scheme that 
effectively estimates the global rotation, significantly boosting the matching performance.
}
\label{Fig.overview}
\end{figure*}

The ReFR approach 
is tested on cross-spectrum image matching datasets, VIS-IR, VIS-NIR, and VIS-SAR. 
Experimental results show that the ReFR approach can extract robust feature descriptors and keypoints, 
and achieve the state-of-the-art matching performance
on multispectral images when the image are undergoing large rotation change.
%by training it on relatively small amount of training data and epochs.

The contributions of the proposed ReFR approach can be summarized as follows: 
\begin{itemize}
\item This work proposes an architecture, ReFR-Net, 
that is able to jointly extract rotation equivariant feature description 
and detect repeatable keypoints
on multispectral images of large rotation view change.

\item This work proposes a loss function, Rotation-equivariance Magnifying (ReM) loss, 
      to enhance the ability of the ReFR-Net learning rotation equivariant features 
      while reducing the effect of \thenoise noise on the feature description.
\item This work proposes a scheme, Quantized Global Orientation Estimation (QGOE), 
that provides a reliable estimation of the orientation difference between two images. 
QGOE helps convert rotation equivariant features to rotation invariant descriptors on multispectral images. 
% \item The ReFR approach is tested on the VIS-IR, VIS-NIR and VIS-SAR datasets, 
% and achieves the state-of-the-art matching performance. 
\end{itemize}

\section{Related works}

This section reviews feature description methods (descriptors) for keypoint matching 
on multispectral images. 
In the past, many methods have been proposed to improve the matching ability of the descriptors. 
These methods include three categories: 
1) the methods learning the invariant features to geometric transformation, 
especially to rotation change; 
2) the methods learning the features invariant to spectral change; 
and 
3) the methods aiming to learn the features that are invariant to both the spectral change and the geometric transformation.

%%%%%%%%%%%%%%%%%%%%%%%%%%%%%%%%%%%%%%%%%%%%%%%%%%%%%%%%%%%%%%%%%%%%%
\subsection{Rotation Invariant Feature Description} 
Traditional methods such as SIFT \cite{sift} and its variants \cite{surf,orb} typically 
used gradient information to estimate the dominant orientation for keypoints, 
and then aligned the descriptors with it for generating rotation-invariant descriptors. 
The gradient information is used to encode the common information 
and works well between the visible images 
since the pixel values are linearly related. 
To better assign the dominant orientation, 
Yi \textit{et al.} \cite{assign_ori_2016} proposed a learning based method and 
achieved a better rotation invariance. 

Recently, some works attempted to utilize deep learning techniques to learn
feature description of images under rotation change,
% In recent years, the deep learning techniques have been applied to 
% (directly) learn the rotation invariant feature description, 
e.g., \cite{lift_2016}. 
However, the convolutional neural networks (CNNs) and vision transformers (ViTs) do not excel at extracting 
transformation invariant features from images. 
Observing this, some works 
\cite{ebel2019beyond,li2022decoupling,r2d2,tian2020hynet,tian2019sosnet} 
learned the rotation invariant features by augmenting image pairs. 
To enable the CNNs to extract rotation invariant feature, 
ASLFeat\cite{aslfeat} introduced deformable convolutions that can 
adaptively capture local shape context information, improving 
the robustness to transformations including rotation. 
But its ability of encoding rotation invariance is still limited
by the shallow layers using regular CNNs.
GIFT \cite{gift_2019} constructed group equivariant feature by 
encoding them with group convolution, 
then obtained the invariant descriptors using a bilinear pooling operator. 
Lee \textit{et al.} \cite{relf} proposed a method for 
constructing rotation invariant descriptors from 
rotation-equivariant features based upon E(2)-CNNs \cite{e2cnn}. 
Although it has achieved a rather satisfying matching result on visible images, 
it does not work well on multispectral images since its architecture
was designed for single-mode images. 
For multispectral images, learning rotation invariant feature representation 
remains to be challenging.

%%%%%%%%%%%%%%%%%%%%%%%%%%%%%%%%%%%%%%%%%%%%%%%%%%%%%%%%%%%%%%%%%%%%%
\subsection{Spectrum-Invariant Feature Representation} 

The feature representation robust against spectral change plays a key role
in keypoint matching on multispectral images. 
Some studies \cite{sar_sift,os_sift} adapted SIFT to multispectral images and 
achieved a better matching performance.
Since the gradient feature does
not effectively encode the common information across spectra, deep-learning methods 
have been applied to learn the common feature representation between multispectral images. 
They include two categories: 
the two-stage methods that separately detect keypoints and construct 
features; and the one-stage methods that 
jointly detect keypoints and construct features in a single framework. 

Among the two-stage methods is the Key.Net \cite{keynet_2019} and Hardnet \cite{hardnet} that 
employed external keypoint detectors for detecting keypoints. 
Since both the number and the repeatability of the detected keypoints
by the external keypoint detectors may be low across spectra, 
the number of possible correct keypoint correspondences 
is small as well.
Therefore, the total number of built correct correspondences  
may be insufficient, resulting in the low success rate of aligning images. 

The one-stage methods detect keypoints and construct feature description 
in a single framework, which can reinforce each other during training.   
SuperPoint \cite{superpoint} firstly proposed a joint detection and description framework; 
D2-Net \cite{d2net} optimized detection and description simultaneously. 
CMMNet \cite{cmmnet} applied the D2-Net to multimodal images.
MIFNet\cite{mifnet_2025} combined latent diffusion features 
with local features commonly used in image matching to
learn modality-invariant features from single-modality images.
XoFTR \cite{xloftr} adapted the transformer-based LoFTR\cite{loftr} to multispectral image matching.
ReDFeat \cite{ReDFeat} recoupled detection and description  
and achieved satisfactory matching results on multispectral images by 
using an adapter to filter out the spectrum-specific information. 
The problem with these methods is that they do not 
well address the rotation change, especially for larger rotation change. 

\subsection{Rotation and Spectrum Invariant Feature Representation}

Extracting the feature representations that are both rotation and spectrum invariant
is a meaningful but challenging task. 
In the past, 
a lot of hand-crafted methods were proposed \cite{sar_sift,optim_sift,os_sift,rtv_sift} that 
adapted SIFT to multispectral images
by using the variants of gradient feature. 
In order to better encode more common information, other hand-crafted features were also explored. 
RIFT \cite{rift_2020} used a fixed number of log-Gabor filters to compute 
the phase congruency, then 
constructed a maximum index map (MiM) robust against spectral change. 
RIFT2 \cite{rift2_2023} enhances the robustness of the 
original RIFT by incorporating a more efficient rotation-invariance technique.
However, they are limited by the fixed number of the log-Gabor filters. 
R2FD2\cite{r2fd2} used a repeatable feature detector to combine
the multichannel autocorrelation strategy with the log-Gabor wavelets,
and then constructed rotation and spectrum invariant feature descriptors. 
Using the first-order Gaussian steerable filters, GLS-MIFT \cite{gls_mift} 
constructed descriptors robust against spectral change and invariant to rotation.
CSFD-AFM \cite{csfd_afm} constructed cyclic shift feature descriptors
that enabled efficient orientation adjustment through cyclic shifts 
of a 3-D feature array.
Other related methods based on various filters were also proposed 
to extract rotation invariant features\cite{lghd_2015,mfd_2017,lpdf_2013,Chen03122024,srift_2020,ecrift_2023}.
The performance of these methods is limited by the ability of 
the handcrafted descriptors representing the common information; 
and their generalization ability to other spectra is also limited.

Deep learning methods have also been applied to learn the invariant features. 
TRFeat\cite{trfeat} introduced a circular sampling convolutional layer
to achieve rotation invariance of feature representation.
It was tested for the rotation angle in $[-20^{\circ}, 20^{\circ}]$
and gave a slight performance increase on rotated image pairs 
over SuperPoint\cite{superpoint} utilizing regular CNNs. 
Although existing methods have made significant progress in extracting either rotation invariant or
spectrum-invariant features, 
extracting the features that are invariant to both rotation and spectral change
remains to be an open problem, especially for large view change. 
This work proposes the ReFR approach to address this problem 
from the perspective of the neural network architecture 
and loss function on multispectral images. 

% % \subsection{FROD Loss for contrastive-learning on descriptors}

%%%%%%%%%%%%%%%%%%%%%%%%%%%%%%%%%%%%%%%%%%%%%%%%%%%%%%%%%%%%%%%%%%%%%
\section{Rotation Invariant Feature Description}
This section discusses extracting the rotation invariant feature for constructing descriptors 
on multispectral images. 
The extraction process includes three main steps: 
1) extracting rotation equivariant features with the proposed ReFR-Net trained with the ReM loss function; 
2) estimating the relative orientation between images with the designed QGOE scheme; 
and 3) generating rotation invariant descriptors based on step 1) and 2). 

%%%%%%%%%%%%%%%%%%%%%%%%%%%%%%%%%%%%%%%%%%%%%%%%%%%%%%%%%%%%%%%%%%%%%
\subsection{ReFR-Net: Rotation Equivariant Feature Representation Network} 
\label{subsec:ReFR-Net}
\begin{figure}[h]
\centering
\includegraphics[width=0.48\textwidth]{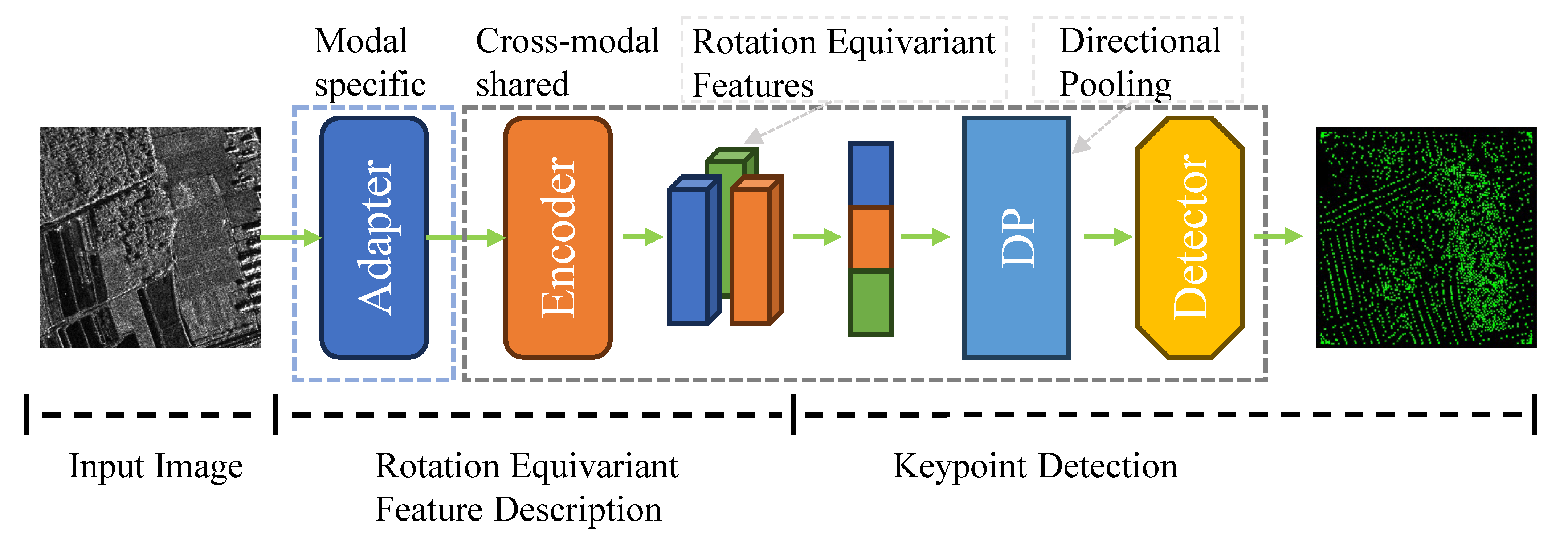}
\caption{The ReFR-Net is composed of a modal-specific adapter, 
a shared cross-modal encoder, and a keypoint detector. 
The adapter and encoder utilize E(2)-CNNs \cite{e2cnn} for learning rotation equivariant feature representation. 
A directional pooling scheme is designed to select the sub-features
along correspondent orientations for detecting  
repeatable keypoints.
}
\label{Fig:net_structure}
\end{figure}

The ReFR-Net aims to extract rotation equivariant feature representation 
from multispectral images. 
The architecture of ReFR-Net is shown in Fig. \ref{Fig:net_structure}.
Following the ReDFeat \cite{ReDFeat}, 
the ReFR-Net is designed to be a joint detection and description architecture. 
It is composed of 1) the spectral adapters and shared encoder for generating spectrum-invariant feature representation,
and 2) the detection head for detecting keypoints from the generated feature representation.
We use the E(2)-steerable CNNs \cite{e2cnn} to construct 
the structure of the spectral adapters and shared encoder,
allowing the extracted features to be rotation equivariant. 
The keypoints are also detected in the ReFR-Net with the detection head.
To make the detected keypoints repeatable across rotations,
we also design a directional pooling scheme that
selects the directional sub-feature representing the dominant orientation for keypoint detection.

Rotation equivariant feature extractor can be formulated as follows. 
Following the notation in \cite{e2cnn, 3D}, 
we let a mapping $f: \mathbb{R}^2 \rightarrow \mathbb{R}^n$ denote
the $n$-channel feature maps output of the neural network.
The neural network maps an image $I$ to the feature maps $f$ by 
$ f = \Phi (I)$. 
Let $T_{\theta}$ denote the rotation operation on $I$ by $\theta$ degree, 
then the rotated image $T_{\theta} (I)$ is fed to the neural network, yielding 
the feature map $\Phi ( T_{\theta} (I) )$. 
The equivariant feature representation satisfies 
\begin{equation}
\Phi ( T_{\theta} (I) )( \mathbf{x} ) = \pi (\theta) \cdot \Phi(I) ( T_{\theta}^{-1} \mathbf{x} ). 
\label{eq:rot_equi_def}
\end{equation}
In (\ref{eq:rot_equi_def}), the feature vector of $\Phi(I)$ at $T_{\theta}^{-1} \mathbf{x}$ 
is first moved to $\mathbf{x}$ in $\Phi ( T_{\theta} (I) )$, and then is operated by 
$\pi (\theta)$. $\pi (\theta)$ can be a certain rotation operation related to the network structure.
Equation (\ref{eq:rot_equi_def}) says when the image is rotated by $\theta$, 
the feature maps are accordingly rotated by the same $\theta$, followed by an action 
$\pi (\theta)$ on the feature vector at every pixel $\mathbf{x}$. 
The action of $\pi (\theta)$ will be useful for modeling the rotation invariant feature representation. 

In the proposed ReFR-Net, we construct a network architecture which can extract 
rotation equivariant feature representation 
by stacking steerable layers from \cite{e2cnn}. Since every layer 
is able to generate equivariant features, stacking them will still follow
the same transformation law with each layer 
and the whole architecture hence generates equivariant features. 
In ReFR-Net, the operation $\pi(\theta)$ will simply be a cyclic shift operation 
to the feature vector.
The feature maps output of ReFR-Net are of shape $[C,|G|,H,W]$, 
where $C$ is the number of sub-features for each direction of the rotation group $G$, and 
$|G|$ is the number of orientations in $G$.
When the input image is rotated, the feature maps will shift along the $G$ dimension by
$s$ which is determined by the rotation angle $\theta$, 
\begin{equation}
\label{eq:fea_align}
    s=mod\left(round\left(\frac{\theta}{360^{\circ}} \cdot |G|\right), |G|\right)
\end{equation}

Given a pair of images, $I_1(y,x)$ and $I_2(y,x)$ 
\footnote{Following the dimensions of the feature map, $(N, C, H, W)$, in deep learning, 
this work uses $(y,x)$ to denote pixel coordinates.}, 
with a relative rotation of $\theta$ between them, 
let $f_1(c, o, y, x)$ and $f_2(c, o, y, x)$
denote the feature maps output of the ReFR-Net, 
then the feature vector $\mathbf{v_1} = f_1 (\cdot, \cdot, y, x) $ at $(y, x)$ 
and its correspondent vector 
$\mathbf{v_2} = f_2 (\cdot, \cdot, T_{\theta}^{-1} \cdot [y, x]) $ 
will differ by only a shift determined by $\theta$. 
In practical applications, since the $\theta$ is unknown the shift $s$ 
needs to be determined. To this end, we design quantized global orientation estimation (QGOE) to 
determine $s$ (see Section \ref{subsec:qgoe}). 

Once $s$ is determined, 
we cyclically shift back $\mathbf{v_2}$ by $s$, which theoretically 
ends with a feature vector aligned with $\mathbf{v_1}$. 
After cyclic shift, 
the relative rotation invariant descriptor $\mathcal{D}_2$ at pixel 
$T_{\theta}^{-1} \cdot [y, x]$ of shape $C \times |G|$ can be obtained by
flattening the rotation equivariant feature 
$f_2 (\cdot, \cdot, T_{\theta}^{-1} \cdot [y, x]) $
along the $G$ dimension.
Since $T_{\theta}^{-1} \cdot [y, x]$ in $f_2$ corresponds to $(y, x)$ in $f_1$, 
simply flattening $\mathbf{v_1} = f_1 (\cdot, \cdot, y, x) $ will generate 
a descriptor $\mathcal{D}_1$ that is matched with $\mathcal{D}_2$. 

In addition to extracting feature description, the ReFR-Net can also 
detect keypoints. However, the detection head for keypoints 
employs the structure in \cite{ReDFeat} which is not rotation equivariant. 
To make the detected keypoints repeatable for the rotated images, 
this work designs a directional pooling scheme. 
Let $\mathbf{f} \in \mathbb{R}^{C \times |G| \times H \times W}$
denote the feature map output of the backbone. 
For each pixel $(y,x)$, there are $|G|$ sub-feature vectors $\mathbf{v}^{g}(y,x) \in \mathbb{R}^{C}$, 
$g=0, \ldots, |G|-1$, 
and among them we wish to find a ``pivot'' sub-feature vector for detecting keypoints 
such that they are repeatable across images. 
For this purpose, we select the sub-feature $\mathbf{v}^{g^*} (y,x)$  with 
\begin{equation}    
\label{eq:init_element_top_ranked}
g^*(y,x) = \arg \max_{g} \mathbf{f}(0,g,y,x). 
\end{equation}
Here, $g^*(y,x)$ is the orientation on 
which the first element of the sub-feature vector $\mathbf{v}^{g^*}(y,x)$ achieves the maximum value 
in all the first elements of the sub-feature vectors. 

Then, at each pixel $(y,x)$ we can get a $C$-dimensional vector
$\mathbf{f}(\cdot,g^*,y,x)$, 
and the 
feature map $\mathbf{f}(\cdot,g^*, \cdot, \cdot)$ can be used 
to detect repeatable keypoints. 
Note that, the training process helps generate more and more accurate 
$g^*(y,x)$, 
and hence $\mathbf{f}(\cdot,g^*,y,x)$ are more likely to be 
correspondent across images, which ensures the keypoint repeatability. 

% The designed directional pooling scheme also 
% helps improve the robustness of the QGOE scheme (see Section \ref{subsec:qgoe}), 
% since the determined $g^*(y,x)$ serves as the dominant orientation
% in the coarse matching stage of the QGOE.

\subsection{The Loss on Rotation Equivariant Features}
The loss function helps the ReFR-Net generate aligned rotation equivariant feature 
representation from two images.
The output features are of shape $[C,|G|,H,W]$. 
When $I_1(y,x)$ and $I_2(y,x)$ differ by a rotation degree $\theta$, 
we wish to draw close 
the feature vector $\mathbf{v_1} = f_1 (\cdot, \cdot, y, x) $ at $(y, x)$ in 
$I_1(y,x)$ and its correspondent vector 
$\mathbf{v_2} = \pi (\theta) \cdot f_2 (\cdot, \cdot, T_{\theta}^{-1} \cdot [y, x]) $ in $I_2(y,x)$. 
Here, $\pi (\theta)$ denotes the shift operation on the feature vectors.

Since the cosine similarity is applied in this work, 
concatenating all the sub-features along all directions may 
make the correspondent sub-features along some directions of lower cosine similarity 
be overshadowed by other directions of higher cosine similarity, especially 
during the hard-mining process.
To address this, 
this work puts separate constraints on the correspondent sub-features, 
which effectively prevents the over-dominance by some directions.
To enhance the rotation equivariance of the learned features,
we further introduce a rotated test image with a known rotation degree
and require 
the correspondent sub-features between the reference image and 
the rotated test image to be close. 
This will force the sub-features along correspondent directions to 
be close and hence enhance the equivariance.

\subsubsection{The Loss Function on Sub-features along Each Direction}

We first design a group contrastive loss using multiple negative samples
on the basis of the FROD loss designed in our previous work \cite{frod}, 
to measure directional similarity between correspondent sub-features.
The individual sub-features along different directions 
are relatively independent. 
To let all sub-features equally contribute to the matching ability of 
descriptors, 
we apply the FROD loss to the sub-features along each direction separately. 
We continue to use the multiple negative samples like in the FROD Loss \cite{frod}, 
which pushes far the hardest negative samples from both the test and reference images
and thereby enhances the distinctiveness of the feature descriptions. 

Let $I_r\left(y,x\right)$ and $I_t\left(y,x\right)$ be the reference and the test images, respectively.
Select $N$ pairs of corresponding rotation equivariant features 
$\{\left(\mathbf{x}_i^r, \mathbf{x}_i^t\right)\}^{N - 1}_{i=0}$
as the input to the FROD loss, and let 
$\mathcal{D}_r=\{\mathbf{x}_i^r \in \mathbb{R}^{C\times |G|}, i=0,\ldots, N - 1 \}$, denote the set of features from the reference image
where $\mathbf{x}_i^r$ is composed of $|G|$ directional sub-features 
with each sub-feature of length $C$; 
$\mathcal{D}_t=\{\mathbf{x}_i^t \in \mathbb{R}^{C\times |G|}, i=0,\ldots, N - 1 \}$ 
denote the set of features from the test image.

The overall loss on the entire features is formulated as
\begin{equation}
\label{eq:grp_frod}
\groupfrod=
\frac{-1}{N|G|}\sum_{i=0}^{N - 1}\sum_{g=0}^{|G| - 1}\log
\frac{
    \cosinesim{\tau}{\mathbf{x}_i^{r,g}}{\mathbf{x}_i^{t^+,g}}
}
{
    \cosinesim{\tau}{\mathbf{x}_i^{r,g}}{\mathbf{x}_i^{t^+,g}}
    + Z^-_{i, g}
}. 
\end{equation}
Here, $s_\tau$ measures the similarity between vectors 
with temperature $\tau$, 
$
    \cosinesim{\tau}{\mathbf{v}_1}{\mathbf{v}_2}
    = e^{-\cos^{-1}(\frac{\mathbf{v}_1}{|\mathbf{v}_1|} \cdot \frac{\mathbf{v}_2}{|\mathbf{v}_2|})/\tau}. 
$
$Z^-_{i, g} = Z_{inter}^{t^-,g} + Z_{intra}^{r^-,g} + Z_{intra}^{t^-,g}$
is the similarity punishment term for the negative samples with 
\begin{align}
\label{eq:gfrod_neg_sim_punishment}  
    Z_{inter}^{t^-,g}&=\sum_{j_i=0}^{K - 1}{
    \cosinesim{\tau}{\mathbf{x}_i^{r,g}}{\mathbf{x}_{j_i}^{t^-,g}},
    }
    \nonumber\\
    Z_{intra}^{r^-,g}&=\sum_{k_i=0}^{K - 1}{
    \cosinesim{\tau}{\mathbf{x}_i^{r,g}}{\mathbf{x}_{k_i}^{r^-,g}},
    }
    \\    
    Z_{intra}^{t^-,g}&=\sum_{l_i=0}^{K - 1}{
    \cosinesim{\tau}{\mathbf{x}_i^{t,g}}{\mathbf{x}_{l_i}^{t^-,g}}
    } \nonumber
\end{align}

In (\ref{eq:grp_frod}), 
$\mathbf{x}_i^{r,g} \in \mathbb{R}^C$ denotes 
the $g$-th sub-feature of $\mathbf{x}_i^r$; 
$\mathbf{x}_i^{t^+,g}\in\mathbb{R}^C$ is the 
$g$-th sub-feature of $\mathbf{x}_i^t$ correspondent to $\mathbf{x}_i^{r,g}$, 
serving as the positive sample; 
$\mathbf{x}_{j_i}^{t^-,g} \big|_{j_i=0, \ldots, K - 1} \in \mathbb{R}^C$ 
are the inter-image hard-mined negative samples 
for $\mathbf{x}_i^{r,g}$ taken from all the $g$-th sub-features of $\mathcal{D}_t$
which are not correspondent to $\mathbf{x}_i^{r,g}$. 
Note that the hard-mining is performed per direction.
Similarly, 
$\mathbf{x}_{k_i}^{r^-,g} \in \mathbb{R}^C $ are the intra-image hard-mined samples
for $\mathbf{x}_i^{r,g}$; 
$\mathbf{x}_i^{t,g} \in \mathbb{R}^C$ denotes 
the $g$-th sub-feature of $\mathbf{x}_i^t$;
and $\mathbf{x}_{l_i}^{t^-,g} \big|_{l_i=0 , \ldots, K - 1} \in \mathbb{R}^C $ are the intra-image hard-mined
negative samples for $\mathbf{x}_i^{t,g}$.

Increasing $\cosinesim{\tau}{\mathbf{x}_i^{r,g}}{\mathbf{x}_i^{t^+,g}}$
can draw close the anchors and their positive samples, and 
decreasing $Z^-_{i, g}$ can push far the anchor samples and their negative samples. 
Thus, the optimization process on the loss function will generate 
better aligned correspondent feature vectors. 

\subsubsection{The Loss for Enhancing Equivariance}
\label{subsubsec:rem}
Since the ReFR-Net is equivariant to rotation, 
cyclically shifting the feature vectors by the amount determined by the rotation angle
in equation (\ref{eq:fea_align}) should in principle give aligned descriptors
(see the steerable kernels in \cite{e2cnn}). 
For CNNs however, 
since the convolution operation is applied to upright (Cartesian) grids, 
the local region covered by kernel will differ when the 
input images are rotated by a degree other than $90^{\circ}\cdot i, i\in\{0,1,2,3\}$. 
Consequently, the entire supporting region 
for computing the feature vector at a pixel 
will accordingly vary with the rotation, which brings in 
the \thenoise noise. 
The noise causes the discrepancy between the corresponding sub-features,
lowering their similarity and hence 
dampening the equivariance of the extracted features.

To suppress the \thenoise noise and improve the equivariance, 
this work proposes a rotation-equivariance magnifying (ReM) loss. 
The ReM loss introduces a rotated test image by a certain rotation angle such that 
1) it brings a considerable amount of \thenoise noise in the encoded feature descriptions; and 
2) an exact shift for aligning the correspondent sub-features can be determined. 
For this purpose, we choose the rotation to be 
$360^{\circ}/|G|$, the rotation difference between two neighboring 
group elements. 
With the rotated test image, the $N$ pairs of correspondent rotation equivariant features 
can be re-formulated as $N$ triplets: 
$\big \{\left(\mathbf{x}_i^r, \mathbf{x}_i^t, \mathbf{x}_{i, rot}^t \right) \big \}^{N-1}_{i=0}$. 
We require the sub-feature vector $\mathbf{x}_i^{r, g}$ at orientation $g \in G$ 
to be close to its corresponding sub-feature vectors 
$\mathbf{x}_i^{t, g}$ and $\mathbf{x}_{i,\text{rot}}^{t,g'}$, 
where $g' = (g+1)\bmod |G|$.
{
With this constraint, the network is forced to learn to align features
under different distortions caused by \thenoise noise,
thus suppressing the influence of supporting region variation, %\thenoise,
magnifying the rotation equivariance.
}

% According to triangle inequality, 
% $$d \left( \mathbf{x}_i^{t, g}, \mathbf{x}_{i, rot}^{t, (g+1)\ \mathrm{mod}\ |G|} \right) 
% \leq 
%   d \left( \mathbf{x}_i^{t, g}, \mathbf{x}_i^{r, g} \right)   
% + d \left( \mathbf{x}_i^{r, g}, \mathbf{x}_{i, rot}^{t, (g+1)\ \mathrm{mod}\ |G|} \right). 
% $$ 
% Therefore, incorporating the requirement indirectly draws close  
% $\mathbf{x}_i^{t, g}$ and $\mathbf{x}_{i, rot}^{t, (g+1)\ \mathrm{mod}\ |G|}$, 
% which hence enhances the rotation equivariance of extracted feature vectors. 

With the rotated test image, we formulated the rotation-equivariance magnifying (ReM) loss 
to be 

% \begin{equation}
%     \label{eq:frodplus_simplified}
%     \mathcal{L}_{ReM} = -\frac{1}{N|G|}\sum_{i=1}^{N}\sum_{g=1}^{G}\log
%     \frac{
%         % e^{-\rho_{i,g}^+/\tau} + e^{-\rho_{i,\text{rot}^+,g}/\tau}
%         \cosinesim{\tau}{\mathbf{x}_i^{r,g}}{\mathbf{x}_i^{t+,g}} + 
%         \cosinesim{\tau}{\mathbf{x}_i^{r,g}}{\mathbf{x}_{i,\text{rot}}^{t+,g}}
%     }
%     {
%         % e^{-\rho_{i,g}^+/\tau} + e^{-\rho_{i,\text{rot},g}^+/\tau} + Z_{i,g}^{-}
%         \cosinesim{\tau}{\mathbf{x}_i^{r,g}}{\mathbf{x}_i^{t+,g}} + 
%         \cosinesim{\tau}{\mathbf{x}_i^{r,g}}{\mathbf{x}_{i,\text{rot}}^{t+,g}} + 
%         Z_{i,g}^{-}
%     }. 
% \end{equation}
\begin{equation}
    \label{eq:frodplus_simplified}
    \mathcal{L}_{ReM} = -\frac{1}{N|G|}\sum_{i=0}^{N - 1}\sum_{g=0}^{|G| - 1}\log
    \frac{
        Z_{i,g}^{ReM+}
    }
    {
       Z_{i,g}^{ReM+} + 
        Z_{i,g}^{ReM-}
    }. 
\end{equation}
Here, the term 
$
    Z_{i,g}^{ReM+} = \cosinesim{\tau}{\mathbf{x}_i^{r,g}}{\mathbf{x}_i^{t^{+},g}} + 
        \cosinesim{\tau}{\mathbf{x}_i^{r,g}}{\mathbf{x}_{i,\text{rot}}^{t^{+},g'}}
$
measures the similarities
between the sub-features from the reference image 
and its correspondent sub-features from the non-rotated and rotated test images; 
$Z_{i,g}^{ReM-}$ measures the similarities for positive and negative samples 
across inter-image and intra-image, 
\begin{equation}
    \begin{aligned}
    \label{eq:negsample}
        Z_{i,g}^{ReM-} =\,& Z_{\mathrm{inter}}^{t^-,g} + Z_{\mathrm{inter,rot}}^{t^-,g} + Z_{\mathrm{intra}}^{r^-,g} \\
        + &Z_{\mathrm{intra}}^{t^-,g} + Z_{\mathrm{intra,rot}}^{t^-,g},  \\
    \end{aligned}
\end{equation}
where $Z_{inter}^{t^-,g}$, $Z_{intra}^{r^-,g}$, and $Z_{intra}^{t^-,g}$ are the same as in (\ref{eq:gfrod_neg_sim_punishment}).
$Z_{\mathrm{inter,rot}}^{t^-,g}=
\sum_{m_i=0}^{K - 1}\cosinesim{\tau}{\mathbf{x}_i^{r,g}}{\mathbf{x}_{m_i, \text{rot}}^{t^-,g'}}
$
and 
$
Z_{\mathrm{intra,rot}}^{t^-,g}=
% \sum_{j\neq i}d_\tau(\mathbf{x}_i^{t,g},\mathbf{x}_{j,\text{rot}}^{t-,g})
\sum_{n_i=0}^{K - 1}\cosinesim{\tau}{\mathbf{x}_{i,\text{rot}}^{t,g'}}{\mathbf{x}_{n_i,\text{rot}}^{t^-,g'}}
$
are the punishment for negative samples on the rotated image.

\subsection{Quantized Global Orientation Estimation}
\label{subsec:qgoe}

This section discusses how to estimate the rotation difference between two images. 
Once the rotation equivariant features are obtained, one can 
simply compute the (maximum) similarities between a reference feature and every test feature 
by exhaustively shifting it by $|G|$ times, then build the matches according to the similarities. 
Nevertheless, the computational burden of this approach is high due to the $|G|$-times shift. 
Consequently, a dominant orientation for keypoints or the rotation difference between two feature vectors is still desired. 

\begin{figure}[h]
\centering
\includegraphics[width=0.48\textwidth]{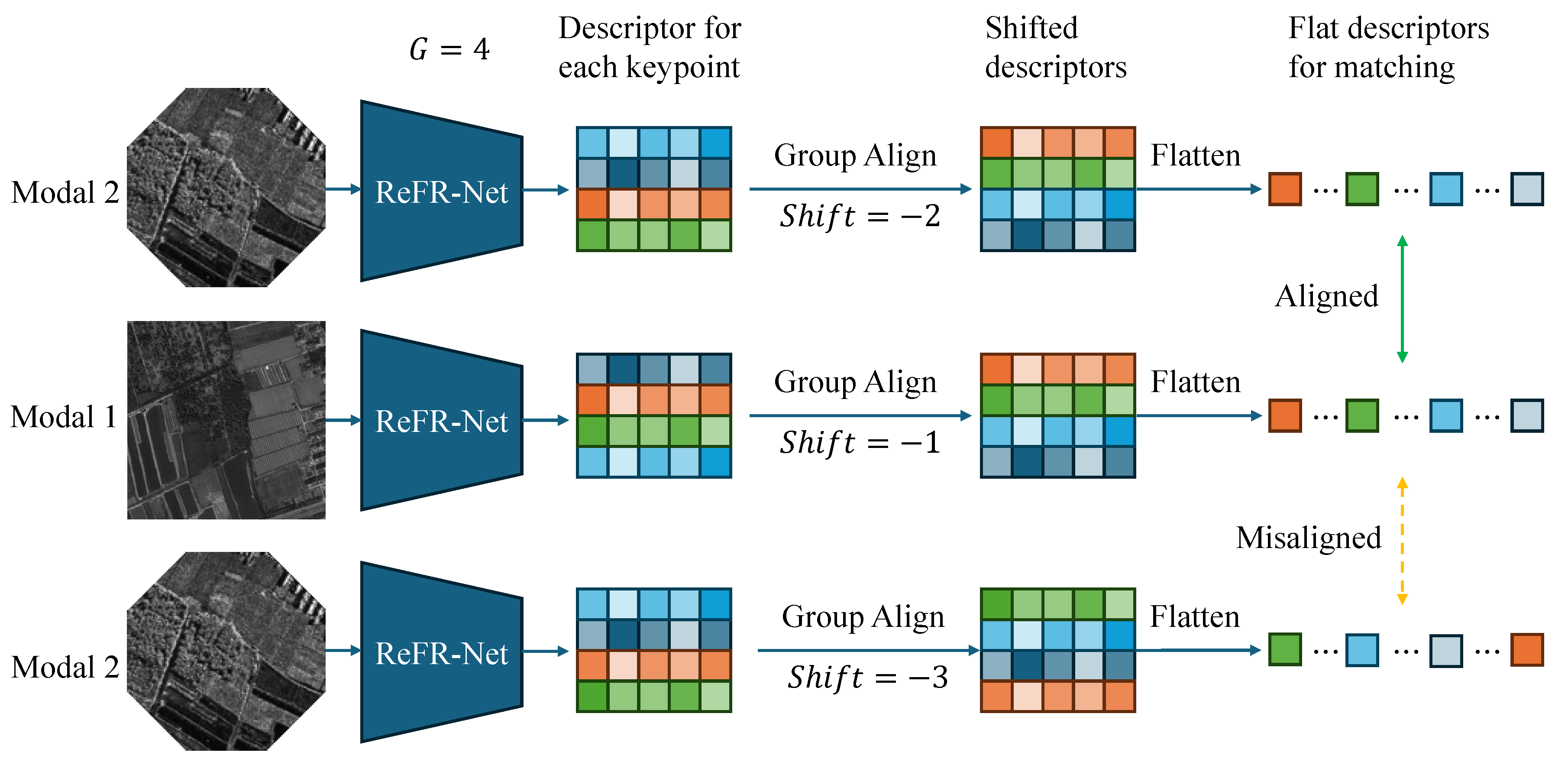}
\caption{
The descriptors may be misaligned due to the ambiguity of the estimated shift with
only the information of individual features. 
}
\label{Fig.method.qgoe_misalign} 
\end{figure}

In [\citenum{relf}], 
a scheme called Group Align was applied to align the rotation equivariant features.
% The normalized sub-feature along $C$ dimension of its leading element ranked top in the leading elements of 
% all sub-features (along $C$ dimension) were used as the dominant orientation. 
The sub-feature whose leading element was ranked highest 
among those of all sub-features was used as the dominant orientation.
However, the highest-ranked leading elements may be close to the second-ranked,
and thus they may be interchanged 
under the noise caused by modality and/or rotation change,
resulting in misaligned descriptors, which is illustrated in Fig. \ref{Fig.method.qgoe_misalign}.
The misalignment causes some keypoints to be incorrectly matched. 

\begin{figure}[h]
\centering
\includegraphics[width=0.48\textwidth]{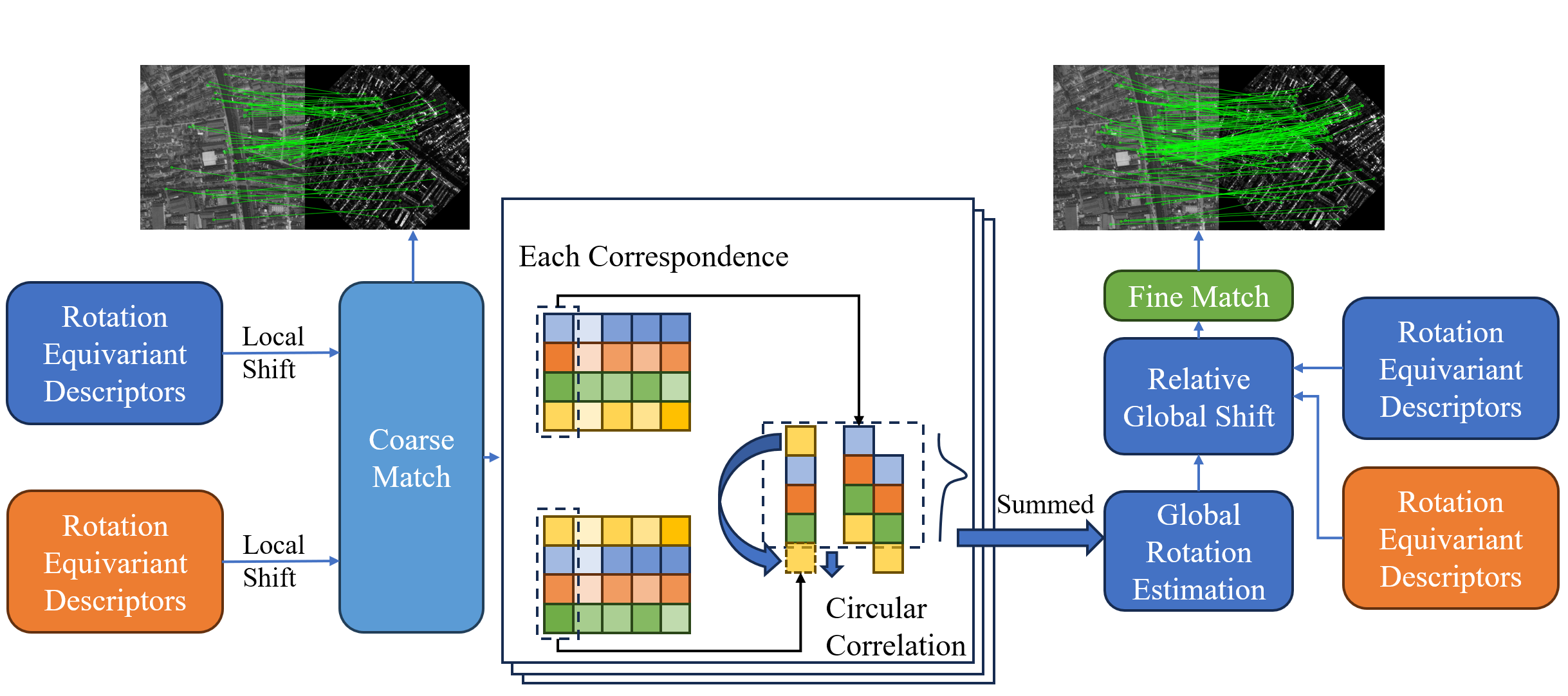}
\caption{Quantized Global Orientation Estimation (QGOE) estimates the 
relative shift of group orientations between images, with which the features are aligned.
By this means, the rotation equivariant features are converted to be rotation invariant.
}
\label{Fig.method.qgoe_overview} 
\end{figure}

Observing that a pair of correspondent feature vectors are identical
subject to a certain cyclic shift determined by the rotation difference, 
we design a coarse-to-fine scheme, Quantized Global Orientation Estimation (QGOE), to 
estimate the cyclic shift which is then used for aligning the feature vectors, 
as shown in Fig. \ref{Fig.method.qgoe_overview}. 
This section still uses the notations 
$\mathcal{D}_r=\{\mathbf{x}_i^r \in \mathbb{R}^{C\times |G|}, i=0,\ldots, N - 1 \}$ 
to denote the set of features from $I_r\left(y,x\right)$, 
and $\mathcal{D}_t=\{\mathbf{x}_j^t \in \mathbb{R}^{C\times |G|}, j=0,\ldots, M - 1\}$ 
to denote that from $I_t\left(y,x\right)$. 
Note that, in the test stage, 
the rotation between $I_r\left(y,x\right)$ and $I_t\left(y,x\right)$ is unknown,
so the relative shift cannot be calculated by (\ref{eq:fea_align}). 
In QGOE, we first initially align 
each feature vector $\mathbf{x}_i^r, i=0,\ldots, N - 1$ and $\mathbf{x}_j^t, j=0,\ldots, M - 1$, 
such that 
the sub-feature vector with its first element taking the maximum value lies in the first place \cite{relf}. 
Then, the aligned feature vectors are matched, ending 
with $K'$ tentatively matched pairs $\{\mathbf{x}_i^r, \mathbf{x}_{j_i}^t\}$, 
$i=0,\ldots, K' - 1$. 
Note that each feature vector is of dimension $C \times |G|$. 
For the pair $\{\mathbf{x}_i^r, \mathbf{x}_{j_i}^t\}$, 
the sub-features $\mathbf{x}_i^{r, c=0}$ and $\mathbf{x}_{j_i}^{t, c=0}$ are normalized and  
the cyclic correlation is applied to them, ending with a $|G|$-dimension vector, 
$ corr_i[s] = corr( \mathbf{x}_i^{r, c=0}, \mathbf{x}_{j_i}^{t, c=0} \downarrow_s )$, 
where $\mathbf{x}_{j_i}^{t, c=0} \downarrow_s$ represents the 
cyclically shifted vector by $s=0, \ldots, |G|-1$. 

Since in general all pairs of matched feature vectors roughly have the same 
rotation difference, we can compute the mean of $corr_i[s]$, 
\begin{equation}
\label{eq:mean_shift}
\overline{corr[s]} = \underset{i}{mean}(corr_i[s]),      
\end{equation}
and then obtain the reliable estimation on the global rotation difference that 
achieves the maximum mean correlation, 
\begin{equation}
\label{eq:dom_ori_est}
\Tilde{s} = \arg \max_{s} \overline{corr[s]}
\end{equation}

In (\ref{eq:mean_shift}), using $corr_i[s]$ as the 
estimated rotation difference for each correspondence
suffers from two possible noises: 1) the mismatches 
in the tentatively matched pairs $\{\mathbf{x}_i^r, \mathbf{x}_{j_i}^t\}$; 
2) the \thenoise noise that may not let $corr_i[s]$ peak at the ground truth shift. 
The mean operation in (\ref{eq:mean_shift}) thus effectively alleviates 
the estimation error, providing a more accurate shift estimation and hence 
a relatively accurate rotation estimation. 
This significantly reduces the misalignment of descriptors,
giving a much better matching performance. 
In comparison with the exhausting scheme in the matching stage, 
QGOE achieves a comparable performance but with significantly less computational cost.

\section{Experimental Results}
\label{sec:experiment}

\subsection{Experiment Settings}

We compare the proposed ReFR 
with SIFT\cite{sift}, RIFT2\cite{rift2_2023}, ReDFeat\cite{ReDFeat}, 
the method proposed in \cite{relf} which is referred to as RELF, 
XoFTR\cite{xloftr}, and XFeat\cite{xfeat}.
For RIFT2, ReDFeat, XoFTR, and XFeat, the open-source code with the pretrained weights (if available) 
and default settings were used.
Since RELF relies on external keypoint detectors, 
its performance may be affected by the inconsistency of the detected keypoints
across spectra. 
For a better comparison, we adapted RELF by putting it in a 
joint detection and description framework, like ReDFeat \cite{ReDFeat}, 
and trained the framework by combining the original loss of RELF
and the detector loss from \cite{ReDFeat}.

In the proposed ReFR-Net, 
the cardinality of the rotation equivariant group, $|G|$, 
in all layers was set to 12,
and the length of the sub-feature along $C$ dimension was set to 64.
Note that, 
each sub-feature corresponds to a rotation $i \cdot 360^{\circ}/|G|$, 
$i=0, \ldots, |G|-1$.
In the ReM loss, the temperature $\tau$ was set to 0.07, and 
the number of negative samples was set to 200.
During training, 
the batch size was set to 2, the optimizer was Adam,
and the learning rate was set to $1\times10^{-3}$ 
and decayed to $1\times10^{-7}$ at the last epoch.
The size of the training images was $192\times192$, 
by following the augmentation behavior in \cite{ReDFeat}.
For all datasets, the ReFR-Net was trained for 250 epochs on an NVIDIA RTX 3090 GPU, 
and the weights of the lowest training loss were used for evaluation.

\subsection{Data and Metrics}

We trained and evaluated the proposed ReFR on cross-spectrum image matching datasets VIS-IR, VIS-NIR, and VIS-SAR from \cite{ReDFeat}. 
The feature pyramid for dealing with scale change was not used, 
as this work mainly deals with the rotation change. 
A rotation transformation from $0^\circ$ to $360^{\circ}$  
with a step of $5^{\circ}$ was applied to the test images,
followed by the transformation used in \cite{ReDFeat}
composed of a cascade of random perspective transformations 
with distortion scale in [0, 0.2], 
random rotation in $[-10^\circ, 10^\circ]$,
and random scaling in $[0.8, 1.0]$.

All of the images were resized to $512\times512$ during test. 
A $3\times3$ window was used to extract the local maxima from the keypoint detection score map,
and the top 5000 keypoints with the highest scores were sampled for matching.
For all methods except XoFTR, 
keypoints and descriptors are fed into a common evaluation pipeline for comparison. 
XoFTR performs transformer-based dense matching
without yielding descriptors, and so its matching result is directly evaluated.

We evaluated the performance using the metrics: number of correct matches (NCM),
success rate (SR), and matching score (MS).
NCM is defined as the average count of correctly matched keypoints over the entire test subset, 
where the error threshold for determining a match to be correct was set to 3 (pixels) 
by following \cite{r2d2}.
SR is defined as the ratio of the number of successfully aligned images to that of all test images,
where the image pairs with 100 or more correct keypoint matches are considered to be successfully aligned. 
MS is defined as the average ratio of the correct matches to the total repeatable keypoints,
by following the definition in \cite{r2d2, superpoint}. 
Note that MS is not applicable to XoFTR, 
since it is a dense matching method and does not detect keypoints.

\subsection{Evaluation Results}
\begin{figure}[h]
\centering
\includegraphics[width=0.48\textwidth]{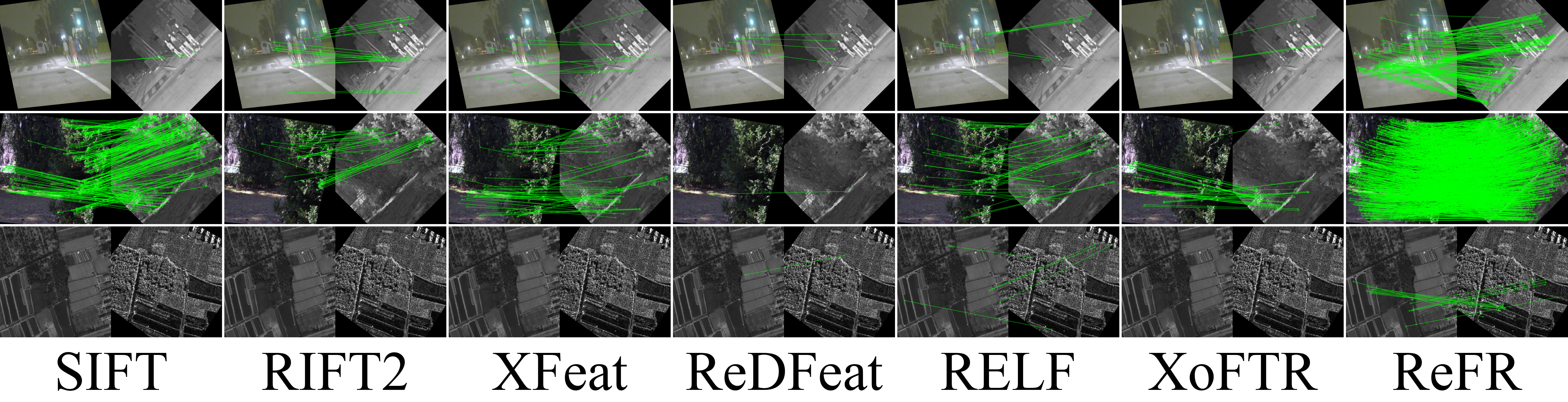}
\caption{Matching results of ReFR and other methods for rotation by $45^\circ$.}
\label{Fig.comp_all_vis}
\end{figure}

Fig. \ref{Fig.comp_all_vis} illustrates the matching results for $45^{\circ}$ rotation, 
from which we can see that the proposed ReFR approach
performed best. Then, we present the quantitative matching results on different datasets.

\subsubsection{Performance on the VIS-IR dataset}
\label{sssec:perf_visir}

\begin{figure}[htbp]
\centering
% 三张对比图 + 右侧共享图例（浅灰圆角框，右上角，无子图序号），横排一行
\subfloat[NCM]{
    \label{Fig.comp_all.vir.ncm}
    \includegraphics[width=0.145\textwidth]{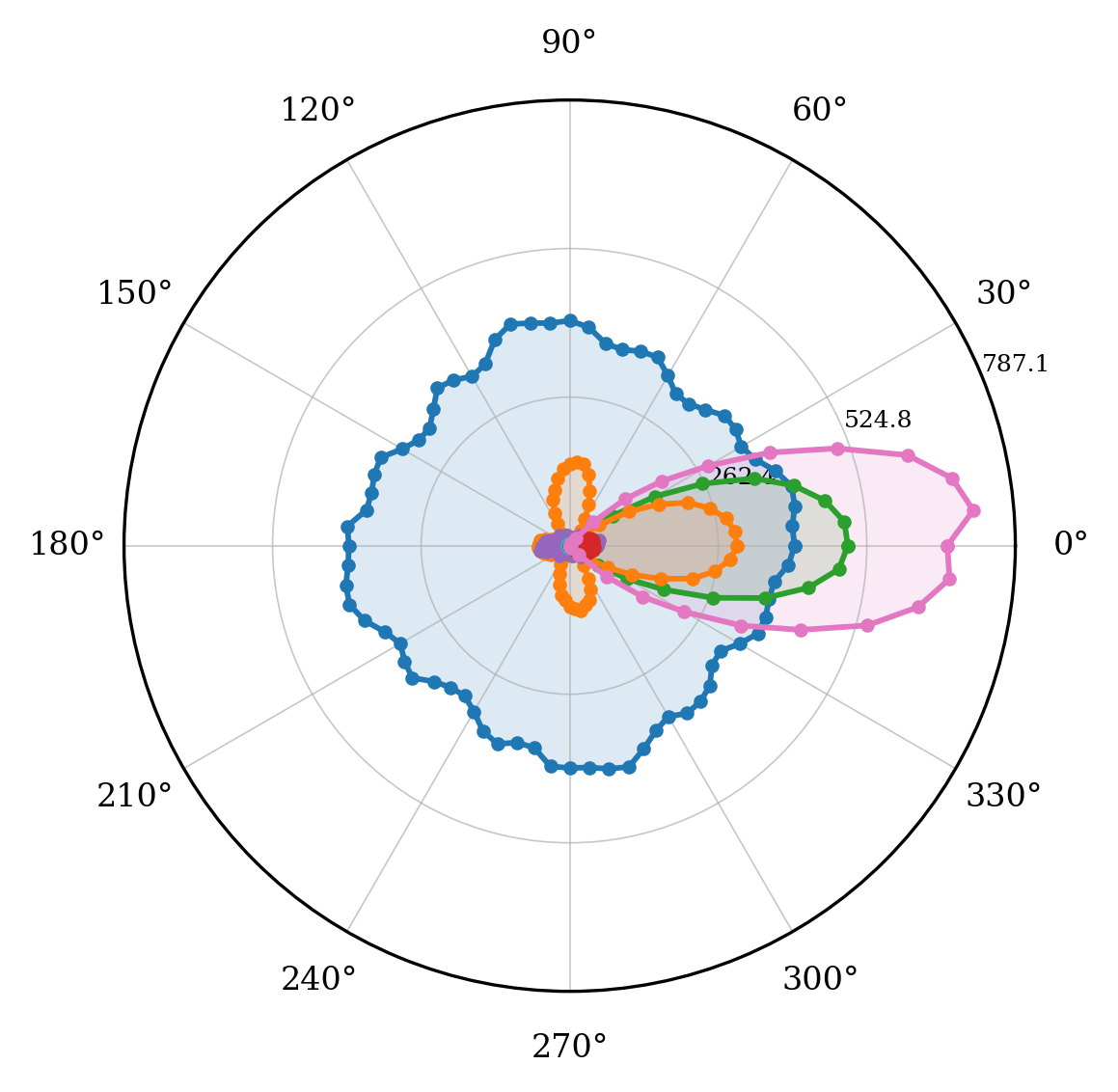}
} \subfloat[MS]{
    \label{Fig.comp_all.vir.mat_score}
    \includegraphics[width=0.145\textwidth]{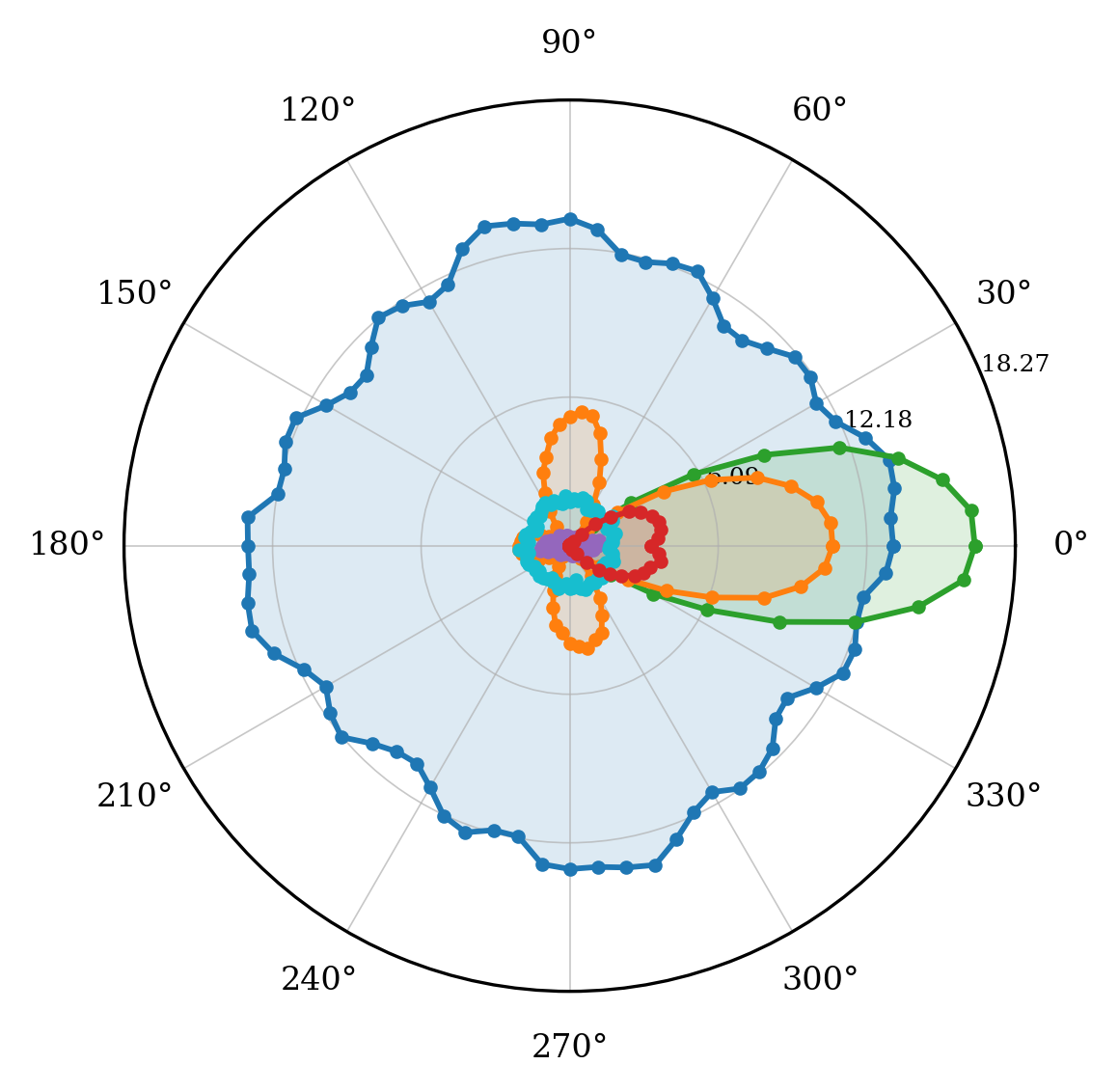}
} \subfloat[SR]{
    \label{Fig.comp_all.vir.succrate}
    \includegraphics[width=0.145\textwidth]{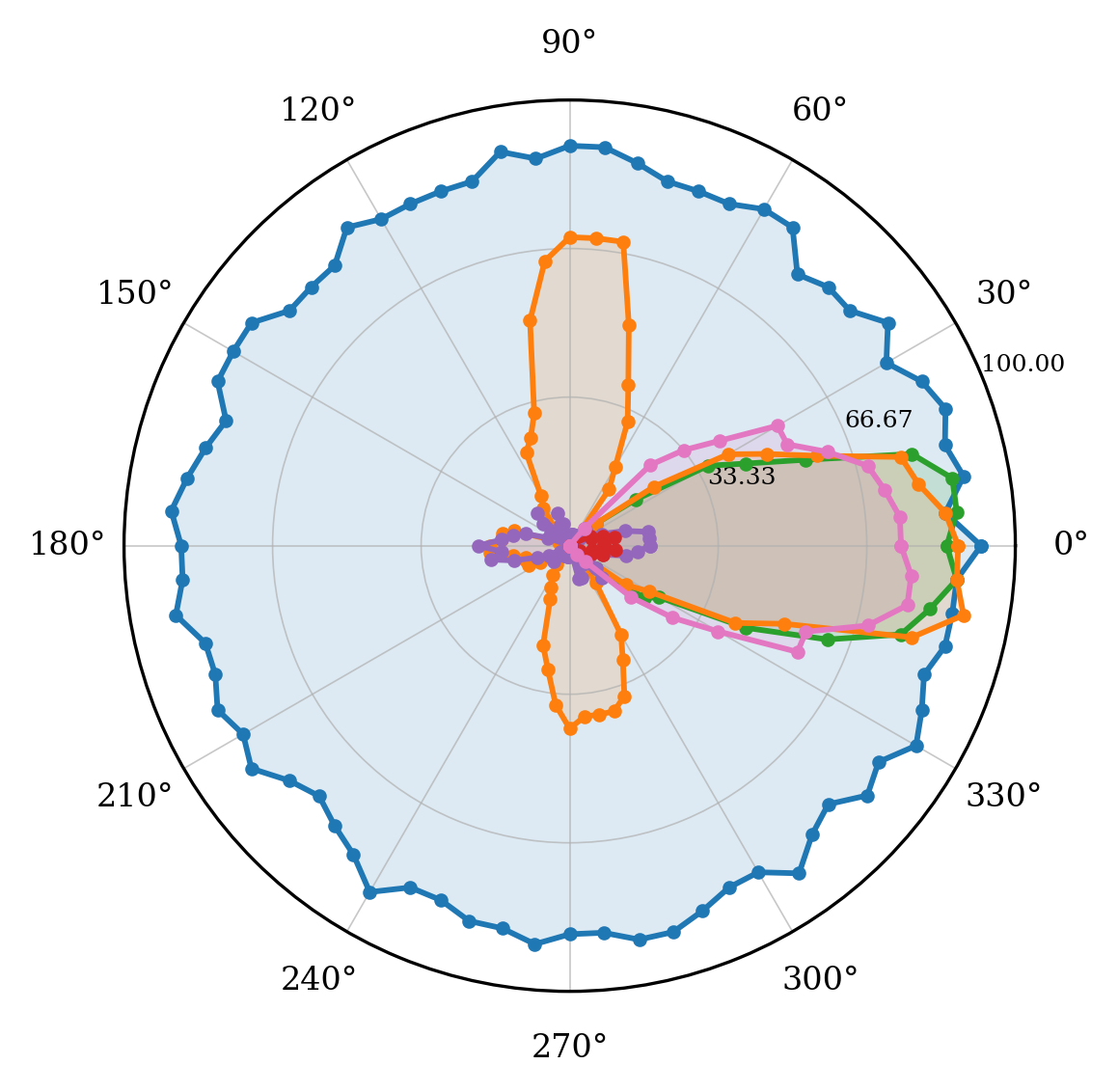}
} \raisebox{\dimexpr 0.145\textwidth - 0.2\baselineskip - \height}{\includegraphics[width=0.03\textwidth]{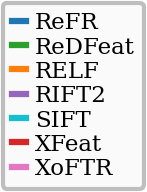}}
\caption{Matching performance on the VIS-IR dataset.}
\label{Fig.comp_all.vir}
\end{figure}

Fig. \ref{Fig.comp_all.vir} gives the matching performance 
under different rotation angles on the VIS-IR dataset.
As shown in Fig. \ref{Fig.comp_all.vir.ncm}, due to the large modality difference,
SIFT and XFeat did not give sufficient correct correspondences as they were mainly designed 
for single-spectrum images. 
RELF \cite{relf} was not initially designed either for cross-spectrum images, 
but we trained it on the VIS-IR dataset, and hence it provided more correspondences than XFeat in $0^\circ$, $90^\circ$, $180^\circ$, and $270^\circ$,
showing its rotation adaptability. 
XoFTR was designed to densely match visual-infrared images,
and obtained the most correspondences when the rotation
fell into $[-25^\circ, 25^\circ]$. 

ReDFeat was also designed to match cross-spectrum images, 
obtaining more correct matches
than ReFR 
when the rotation angle was within $[-15^{\circ}, 15^{\circ}]$. 
% However, when the rotation angle was 
% greater than $45^\circ$ and $30^\circ$ for XoFTR and ReDFeat respectively,
% they did not yield adequate correct matches to successfully align images,
However, 
the success rates of XoFTR and ReDFeat dropped substantially 
when the rotation angles exceeded $45^\circ$ and $30^\circ$, respectively,
as shown in Fig. \ref{Fig.comp_all.vir.succrate}.

As a comparison, the proposed ReFR 
gave over 300 correct matches under any rotation angle, 
owing to its modeling of rotation equivariance. 
For example, when the rotation angle was $45^{\circ}$, 
it gave 339.49 correct matches on average, 
XoFTR gave 59.87 correct matches,
ReDFeat gave 11.41 correct matches, 
RELF gave 8.41 correct matches, and XFeat gave 6.69 correct matches. 
Nevertheless, 
owing to its dense detector-free structure together with specialized cross-modal pre-training, 
% XoFTR performed best when the rotation angle was near $0^{\circ}$ 
XoFTR achieved the highest NCM when the rotation angle was near $0^{\circ}$
where the underlying CNN did not need to process large rotation.

The success rate of different methods
on the VIS-IR dataset is shown in Fig. \ref{Fig.comp_all.vir.succrate}.
Note that at $0^\circ$, only the transformation used 
in \cite{ReDFeat} was applied to the images.
For $0^\circ$ rotation, 
ReFR achieved a success rate of 92.31\%,
while RELF and ReDFeat achieved a success rate of about 85\%.
XFeat did not perform well as it was not designed for multispectral images.
SIFT and RIFT2 did not perform well either, possibly 
due to the insufficient generalization of the handcrafted features. 
For rotated images, 
due to the strict threshold (100 correct matches for being considered to be successfully aligned),
the success rate of SIFT was 0\% for all angles.
RIFT2 built more than 100 correct matches on some images for 
the rotations close to the directions of its log-Gabor filters. 
RELF and the proposed ReFR, which both
utilize group rotational equivariant CNNs, are also directional.
RELF demonstrated better rotation adaptability,
but its performance degraded significantly 
for the rotation not being the multiples of $90^\circ$,
especially for $45^\circ + i\cdot90^\circ,\ i=0,1,2,3$.
This indicates that it is sensitive to \thenoise noise
which peaks at these angles.
In comparison, the rotation equivariance of the ReFR 
is strengthened by the ReM loss,
hence achieved more than 79\% SR on all angles.
The matching score shown in Fig. \ref{Fig.comp_all.vir.mat_score} corresponds to Fig. \ref{Fig.comp_all.vir.ncm}.
Note that the performance of the ReFR was roughly rotational symmetric, 
verifying that the ReFR provides a strong rotation equivariance.

Table \ref{Tab.metric_comp_vir} gives the performance of the compared methods 
under some rotation angles. 
In Table \ref{Tab.metric_comp_vir}, $0^{\circ}$, $30^{\circ}$, and $90^{\circ}$ 
are the orientation centers of directional sub-features of the ReFR; 
$0^{\circ}$ and $90^{\circ}$ are aligned with the coordinate axes of the image, 
hence not introducing extra \thenoise noise (see Section \ref{subsubsec:rem}); 
$45^{\circ}$ and $135^{\circ}$ are on the boundaries of the directional sub-features of the ReFR.
When the rotation was greater than $30^{\circ}$, 
the ReFR outperformed other methods by a large margin on the VIS-IR dataset.
% Also, it performed better in $0^{\circ}$, $30^{\circ}$, and $90^{\circ}$ than 
% $45^{\circ}$ and $135^{\circ}$ which are on the boundaries of the orientations. 

\begin{table}[!ht]
    \centering
    \caption{Performance comparison of different methods on VIS-IR across angles}
    \label{Tab.metric_comp_vir}
    \small
    \setlength{\tabcolsep}{1.5pt}
\begin{tabular}{llccccc}
    \toprule[1.2pt]
    \textbf{Metric} & \textbf{Methods} & \textbf{0} & \textbf{30} & \textbf{45} & \textbf{90} & \textbf{135} \\
    \midrule
    \multirow[t]{7}{*}{\textbf{NCM}} & SIFT & 2.95 & 3.56 & 3.41 & 3.26 & 3.15 \\
     & RIFT2 & 48.15 & 16.15 & 24.56 & 4.92 & 26.23 \\
     & ReDFeat & 491.31 & 173.03 & 11.41 & 0.56 & 0.23 \\
     & RELF & 296.00 & 120.26 & 8.41 & 143.77 & 5.00 \\
     & XFeat & 39.51 & 27.00 & 6.69 & 0.08 & 0.03 \\
     & ReFR & 397.31 & \textbf{349.97} & \textbf{339.49} & \textbf{397.51} & \textbf{340.69} \\
     & XoFTR & \textbf{667.10} & 281.72 & 59.87 & 0.03 & 0.00 \\
    \cmidrule{2-7}
    \multirow[t]{7}{*}{\textbf{SR}} & SIFT & 0.00 & 0.00 & 0.00 & 0.00 & 0.00 \\
    \textbf{(\%)} & RIFT2 & 17.95 & 0.00 & 5.13 & 0.00 & 10.26 \\
     & ReDFeat & 84.62 & 35.90 & 5.13 & 0.00 & 0.00 \\
     & RELF & 87.18 & 41.03 & 0.00 & 69.23 & 0.00 \\
     & XFeat & 7.69 & 0.00 & 0.00 & 0.00 & 0.00 \\
     & ReFR & \textbf{92.31} & \textbf{82.05} & \textbf{82.05} & \textbf{89.74} & \textbf{82.05} \\
     & XoFTR & 74.36 & 53.85 & 25.64 & 0.00 & 0.00 \\
    \cmidrule{2-7}
    \multirow[t]{7}{*}{\textbf{MS}} & SIFT & 1.63 & 2.01 & 1.70 & 1.80 & 1.72 \\
    \textbf{(\%)} & RIFT2 & 1.11 & 0.37 & 0.55 & 0.11 & 0.59 \\
     & ReDFeat & \textbf{16.61} & 5.85 & 0.38 & 0.02 & 0.01 \\
     & RELF & 10.78 & 4.44 & 0.31 & 5.30 & 0.19 \\
     & XFeat & 3.35 & 2.80 & 0.67 & 0.01 & 0.00 \\
     & ReFR & 13.27 & \textbf{11.68} & \textbf{11.44} & \textbf{13.41} & \textbf{11.52} \\
     & XoFTR & - & - & - & - & - \\
    \bottomrule[1.2pt]
\end{tabular}
\end{table}

\subsubsection{Performance on VIS-NIR}
\label{sssec:perf_visnir}
\begin{figure}[htbp]
\centering
% 三张对比图 + 右侧共享图例（浅灰圆角框，右上角，无子图序号），横排一行
\subfloat[NCM]{
    \label{Fig.comp_all.vnir.ncm}
    \includegraphics[width=0.145\textwidth]{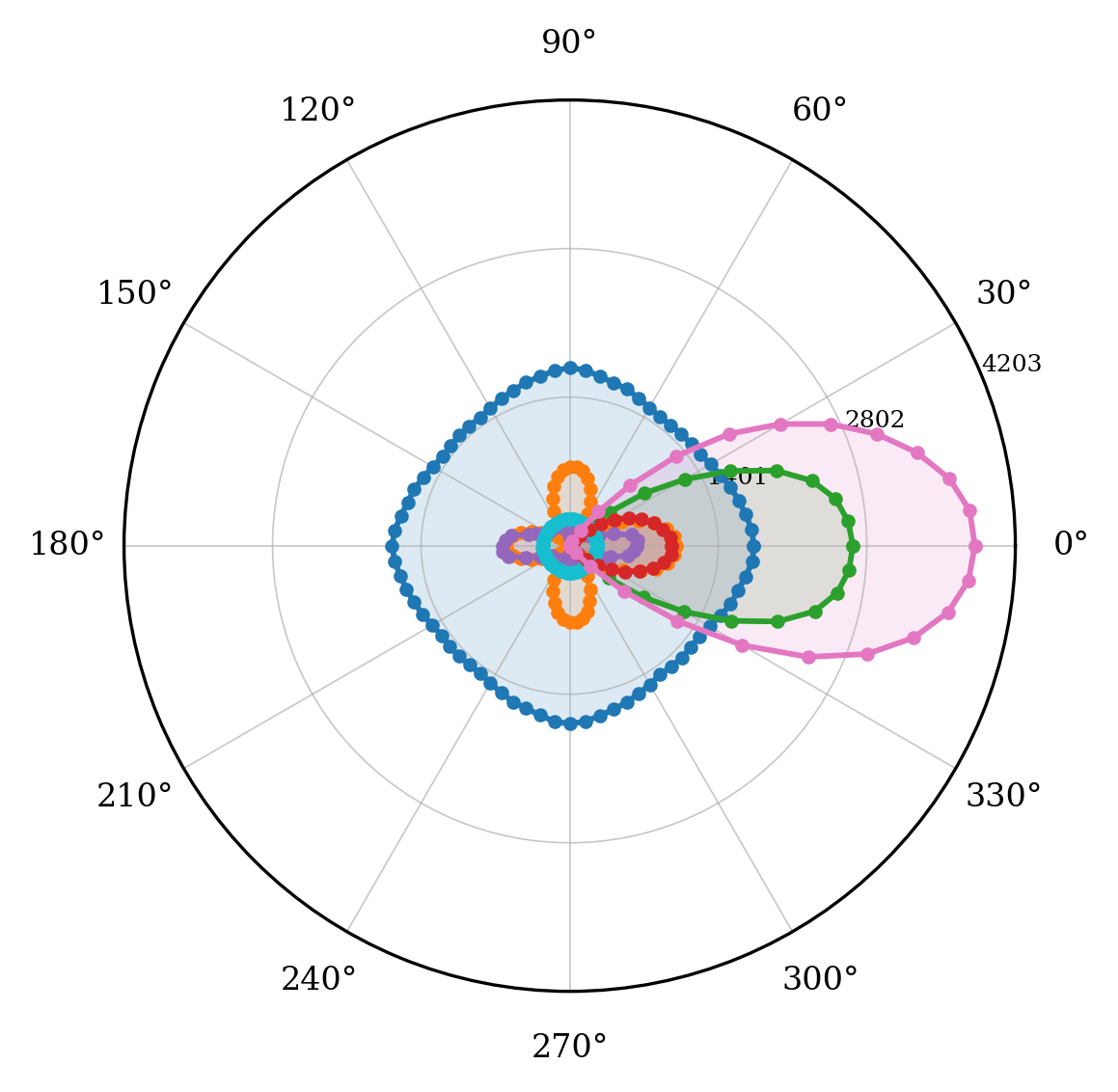}
} \subfloat[MS]{
    \label{Fig.comp_all.vnir.mat_score}
    \includegraphics[width=0.145\textwidth]{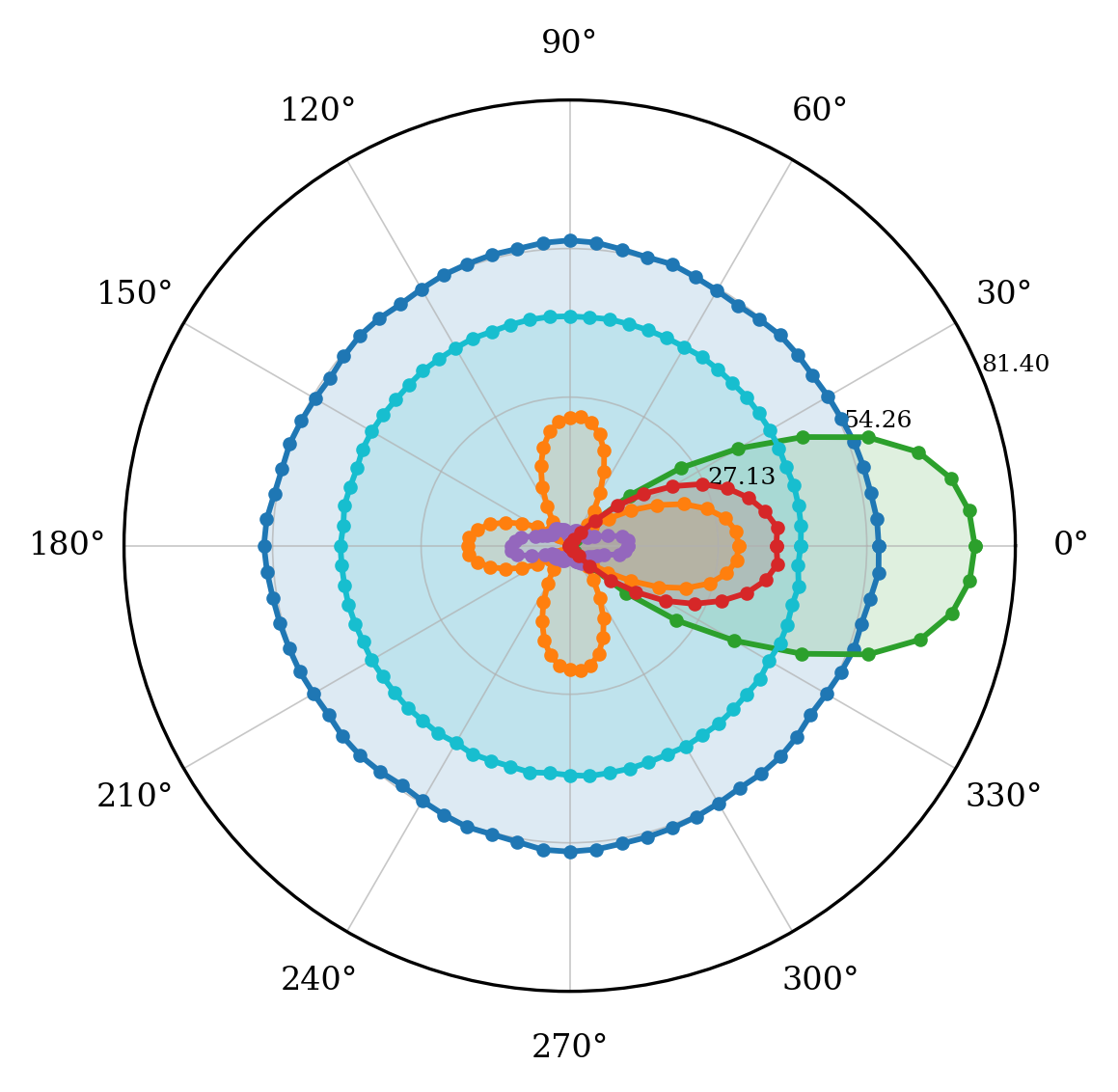}
} \subfloat[SR]{
    \label{Fig.comp_all.vnir.succrate}
    \includegraphics[width=0.145\textwidth]{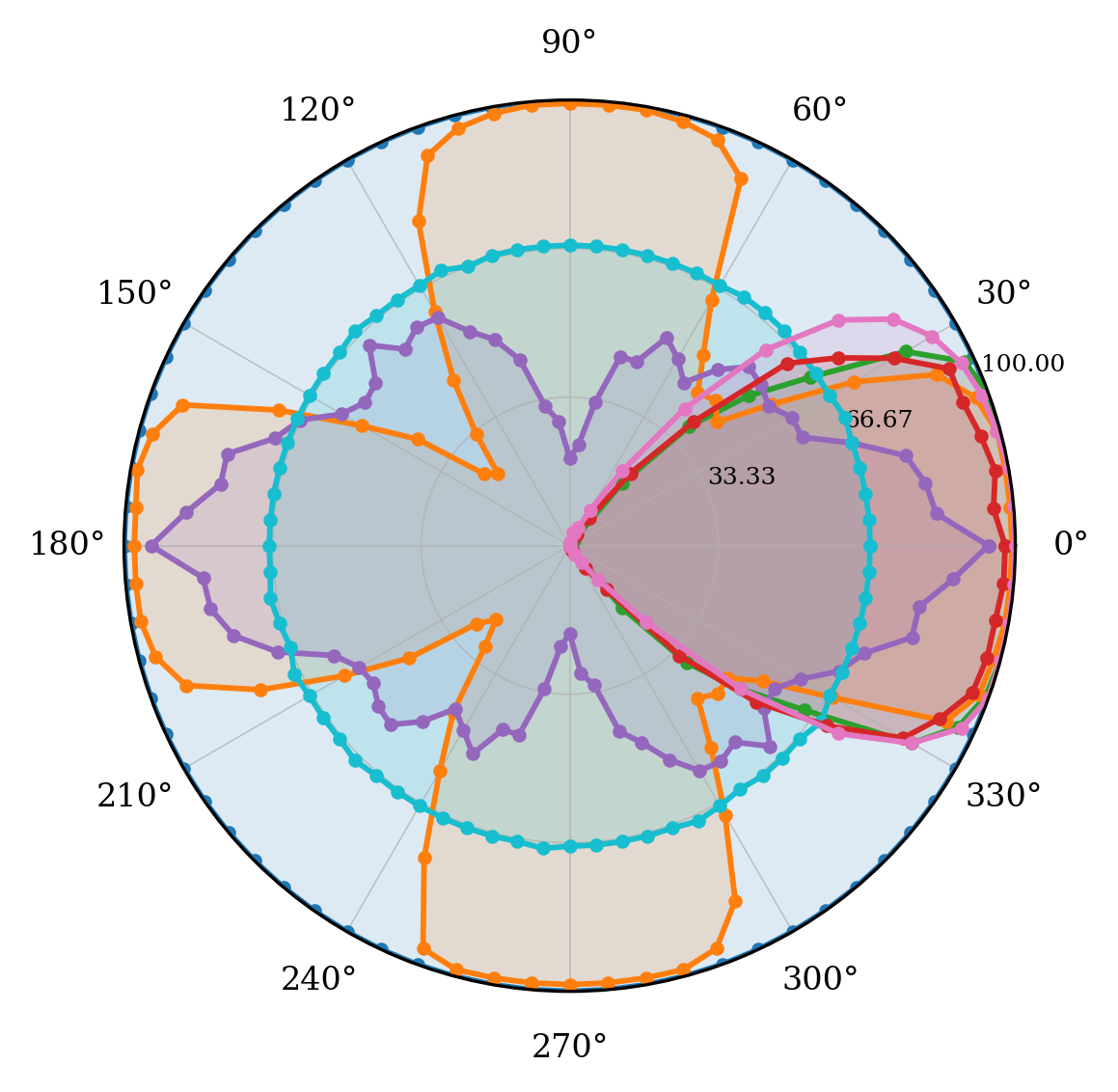}
} \raisebox{\dimexpr 0.145\textwidth - 0.2\baselineskip - \height}{\includegraphics[width=0.03\textwidth]{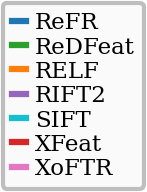}}
\caption{Matching performance on the VIS-NIR dataset.}
\label{Fig.comp_all.vnir}
\end{figure}

Fig. \ref{Fig.comp_all.vnir} demonstrates the performance  
on the VIS-NIR dataset.
Table \ref{Tab.metric_comp_vnir} gives the matching performance under different rotation angles.
As shown in Fig. \ref{Fig.comp_all.vnir.ncm}, 
because of the small spectral difference between the visual and near infrared images in the VIS-NIR dataset,
all methods successfully built a sufficient number of correct correspondences near $0^{\circ}$.
% the alignment of edges and textures was better than on the VIS-IR and VIS-SAR datasets.
% Consequently, all methods successfully built a sufficient number of correct correspondences 
% near $0^{\circ}$.
However, as the rotation angle increased,
XoFTR, ReDFeat and XFeat started to degrade since they 
were not designed for rotated image pairs.

The proposed ReFR built more than 1400 correct matches on all evaluated rotation angles
with the matching score over 53\% and the success rate 100\%,
outperforming other methods by a significant margin for most angles.
In $(-35^{\circ}, 35^{\circ}]$, XoFTR yielded the most NCM for the
same reason on the VIS-IR dataset.
In $[-25^{\circ}, 25^{\circ}]$, ReDFeat yielded the highest 
MS probably because the entire descriptor was dedicated to the matching 
around $0^\circ$.
% XFeat performed better than the ReFR only for $0^\circ$ possibly because it could 
% effectively extract distinctive features from the NIR images which are close to the visible images. 

\begin{table}[!ht]
    \centering
    \caption{Performance comparison of different methods on VIS-NIR across angles}
    \label{Tab.metric_comp_vnir}
    \small
    \setlength{\tabcolsep}{1.5pt}
\begin{tabular}{llccccc}
    \toprule[1.2pt]
    \textbf{Metric} & \textbf{Methods} & \textbf{0} & \textbf{30} & \textbf{45} & \textbf{90} & \textbf{135} \\
    \midrule
    \multirow[t]{7}{*}{\textbf{NCM}} & SIFT & 254.54 & 249.68 & 247.17 & 253.95 & 246.81 \\
     & RIFT2 & 635.29 & 193.98 & 197.65 & 80.88 & 231.67 \\
     & ReDFeat & 2671.14 & 1249.61 & 202.33 & 1.08 & 0.94 \\
     & RELF & 1008.45 & 387.74 & 118.86 & 745.92 & 62.83 \\
     & XFeat & 961.74 & 485.26 & 132.41 & 0.43 & 0.08 \\
     & ReFR & 1735.75 & 1536.27 & \textbf{1490.27} & \textbf{1677.96} & \textbf{1472.17} \\
     & XoFTR & \textbf{3820.97} & \textbf{2295.02} & 801.55 & 0.73 & 0.22 \\
    \cmidrule{2-7}
    \multirow[t]{7}{*}{\textbf{SR}} & SIFT & 67.42 & 67.42 & 68.18 & 67.42 & 68.18 \\
    \textbf{(\%)} & RIFT2 & 93.94 & 57.58 & 56.82 & 19.70 & 63.64 \\
     & ReDFeat & \textbf{100.00} & 87.12 & 37.88 & 0.00 & 0.00 \\
     & RELF & 99.24 & 73.48 & 46.21 & 99.24 & 22.73 \\
     & XFeat & 97.73 & 84.09 & 39.39 & 0.00 & 0.00 \\
     & ReFR & \textbf{100.00} & \textbf{100.00} & \textbf{100.00} & \textbf{100.00} & \textbf{100.00} \\
     & XoFTR & \textbf{100.00} & 93.94 & 62.12 & 0.00 & 0.00 \\
    \cmidrule{2-7}
    \multirow[t]{7}{*}{\textbf{MS}} & SIFT & 42.20 & 42.24 & 42.04 & 41.90 & 41.52 \\
    \textbf{(\%)} & RIFT2 & 10.61 & 3.24 & 3.32 & 1.32 & 3.85 \\
     & ReDFeat & \textbf{74.00} & 35.48 & 5.88 & 0.03 & 0.03 \\
     & RELF & 30.85 & 12.88 & 4.02 & 23.43 & 2.14 \\
     & XFeat & 37.74 & 21.73 & 6.50 & 0.02 & 0.01 \\
     & ReFR & 56.45 & \textbf{54.50} & \textbf{54.36} & \textbf{55.76} & \textbf{54.24} \\
     & XoFTR & - & - & - & - & - \\
    \bottomrule[1.2pt]
\end{tabular}
\end{table}

\subsubsection{Performance on VIS-SAR}
\label{sssec:perf_vissar}

\begin{figure}[htbp]
\centering
% 三张对比图 + 右侧共享图例（浅灰圆角框，右上角，无子图序号），横排一行
\subfloat[NCM]{
    \label{Fig.comp_all.vsar.ncm}
    \includegraphics[width=0.145\textwidth]{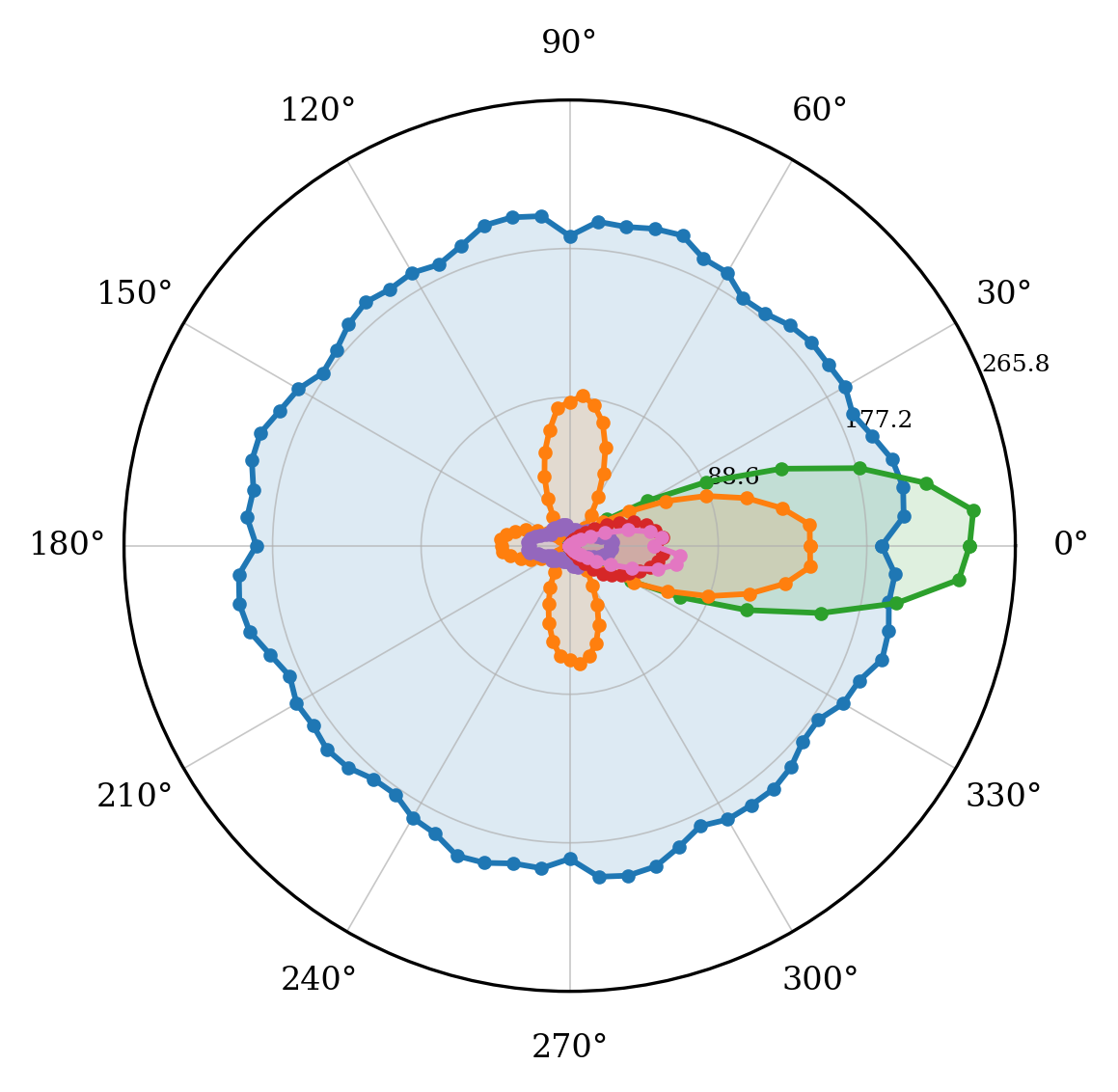}
} \subfloat[MS]{
    \label{Fig.comp_all.vsar.mat_score}
    \includegraphics[width=0.145\textwidth]{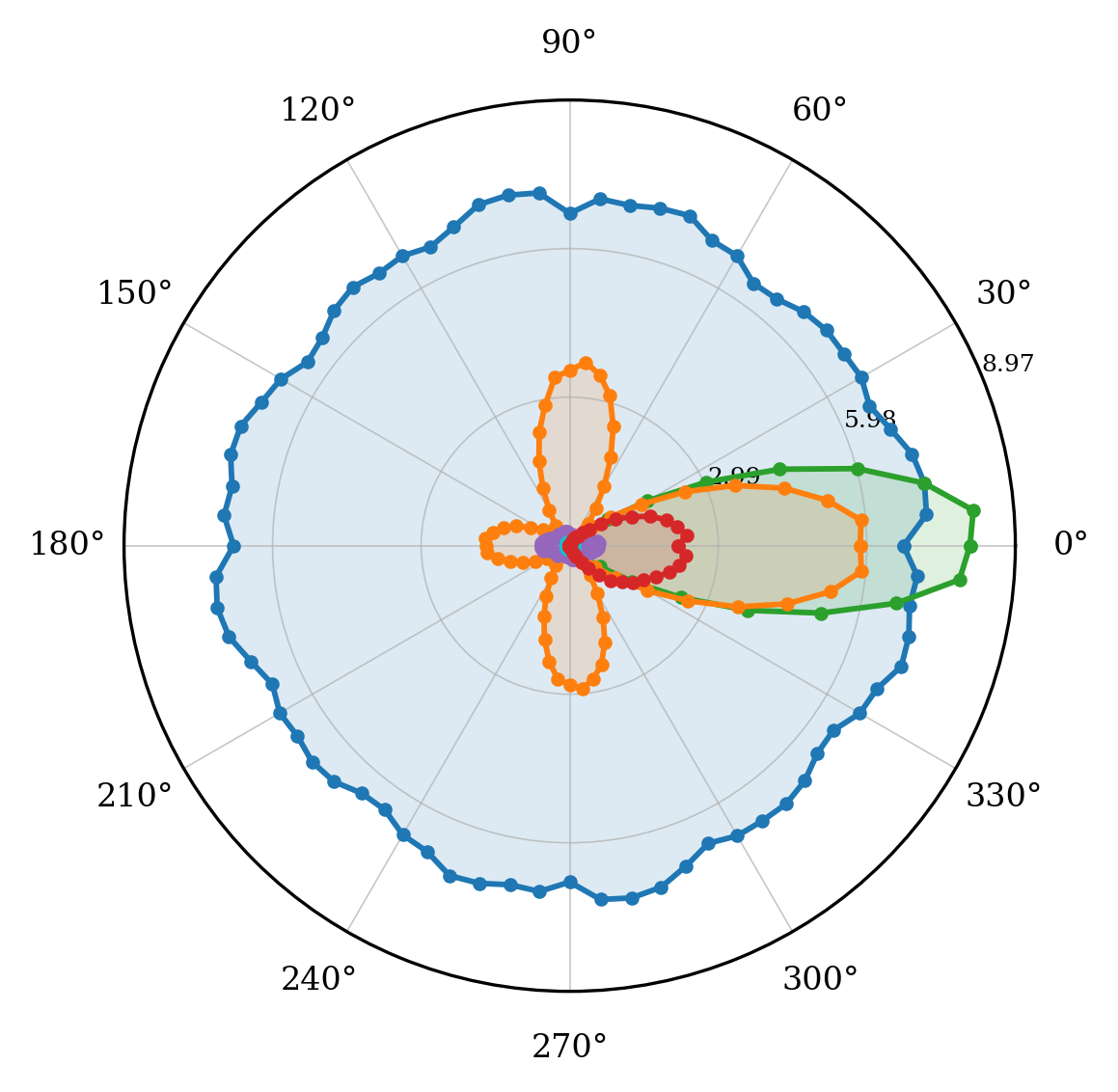}
} \subfloat[SR]{
    \label{Fig.comp_all.vsar.succrate}
    \includegraphics[width=0.145\textwidth]{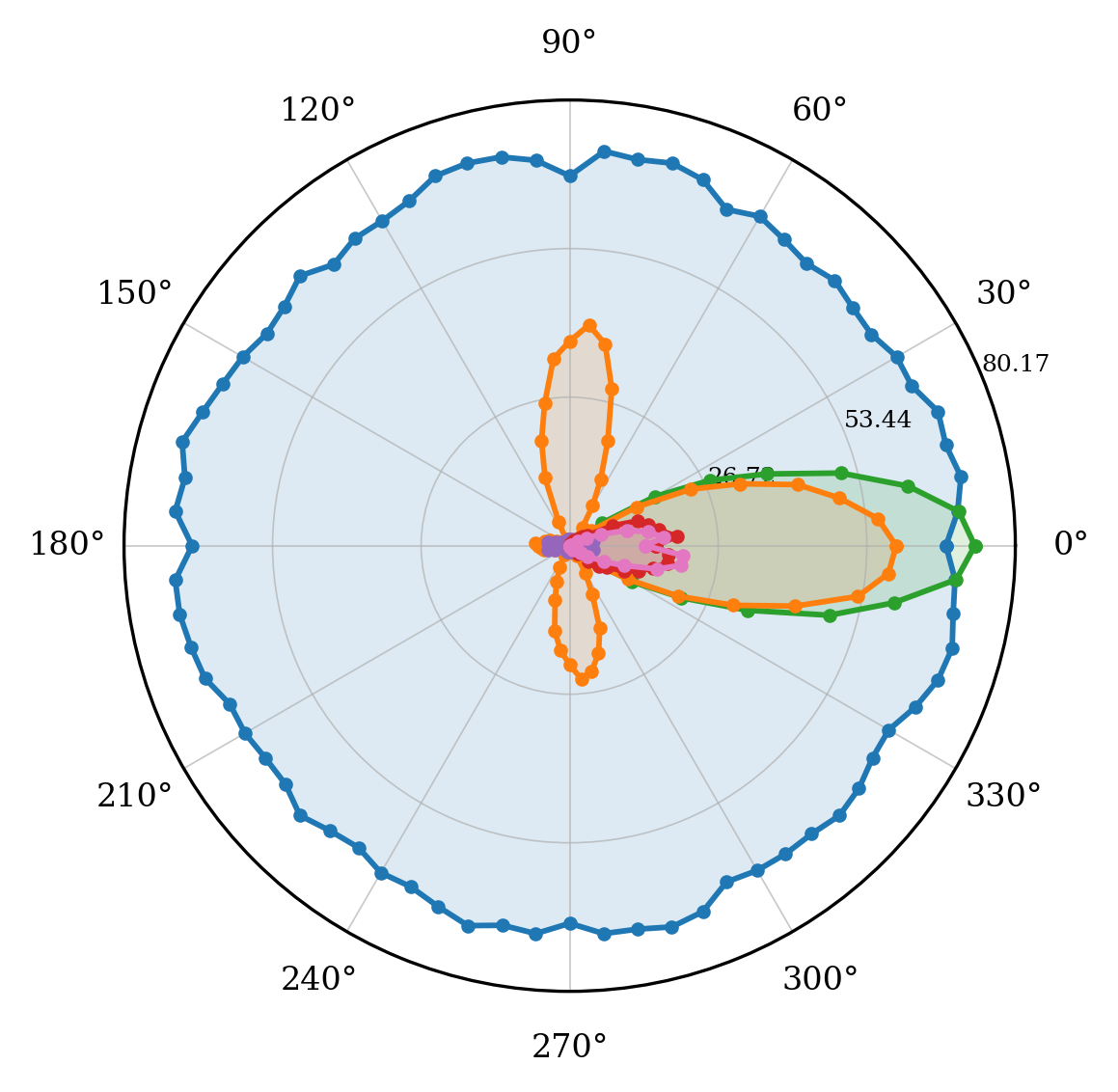}
} \raisebox{\dimexpr 0.145\textwidth - 0.2\baselineskip - \height}{\includegraphics[width=0.03\textwidth]{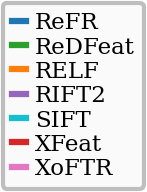}}
\caption{Matching performance on the VIS-SAR dataset.}
\label{Fig.comp_all.vsar}
\end{figure}

Fig. \ref{Fig.comp_all.vsar} shows the performance on the VIS-SAR dataset.
Table \ref{Tab.metric_comp_vsar} gives the matching performance under different rotation angles.
As the modal difference in the VIS-SAR dataset is larger, 
the correct matches built on VIS-SAR were fewer than VIS-IR and VIS-NIR. 
RIFT2 established some correct matches for most angles, but 
gave a lower success rate
possibly due to the strict threshold. 
XoFTR gave a success rate of 13.68\% for $0^\circ$,  and
XFeat gave a success rate of 15.57\% for $0^\circ$,
but their success rate was low out of $[-30^\circ, 30^\circ]$. 
RELF built more than 100 correct matches on 58.73\% of the images for $0^\circ$,
and on 36.79\% of the images for $90^\circ$, 
but built much fewer matches  
for rotations far from the multiples of $90^\circ$.
ReDFeat outperformed ReFR when the rotation angle was in $[-10^{\circ}, 10^{\circ}]$, 
but its performance degraded outside of $[-10^{\circ}, 10^{\circ}]$. 
ReDFeat gave 53.39 correct matches on average at $30^\circ$ rotation.
The proposed ReFR built more than 150 correct keypoint matches 
and achieved a success rate higher than 60\% under any rotation angle.

\begin{table}[!ht]
    \centering
    \caption{Performance comparison of different methods on VIS-SAR across angles}
    \label{Tab.metric_comp_vsar}
    \small
    \setlength{\tabcolsep}{1.5pt}
\begin{tabular}{llccccc}
    \toprule[1.2pt]
    \textbf{Metric} & \textbf{Methods} & \textbf{0} & \textbf{30} & \textbf{45} & \textbf{90} & \textbf{135} \\
    \midrule
    \multirow[t]{7}{*}{\textbf{NCM}} & SIFT & 0.47 & 0.51 & 0.46 & 0.48 & 0.46 \\
     & RIFT2 & 24.25 & 12.45 & 12.11 & 8.45 & 14.17 \\
     & ReDFeat & \textbf{238.58} & 53.39 & 6.22 & 0.41 & 0.38 \\
     & RELF & 143.30 & 40.67 & 10.96 & 85.72 & 5.61 \\
     & XFeat & 51.22 & 25.36 & 8.29 & 0.19 & 0.06 \\
     & ReFR & 186.13 & \textbf{189.71} & \textbf{185.76} & \textbf{184.72} & \textbf{186.57} \\
     & XoFTR & 50.50 & 7.76 & 1.50 & 0.04 & 0.01 \\
    \cmidrule{2-7}
    \multirow[t]{7}{*}{\textbf{SR}} & SIFT & 0.00 & 0.00 & 0.00 & 0.00 & 0.00 \\
    \textbf{(\%)} & RIFT2 & 1.65 & 0.24 & 0.71 & 0.94 & 0.47 \\
     & ReDFeat & \textbf{72.88} & 17.69 & 0.00 & 0.00 & 0.00 \\
     & RELF & 58.73 & 13.92 & 0.00 & 36.79 & 0.00 \\
     & XFeat & 15.57 & 3.77 & 0.94 & 0.00 & 0.00 \\
     & ReFR & 67.69 & \textbf{67.92} & \textbf{67.45} & \textbf{66.51} & \textbf{68.63} \\
     & XoFTR & 13.68 & 1.65 & 0.00 & 0.00 & 0.00 \\
    \cmidrule{2-7}
    \multirow[t]{7}{*}{\textbf{MS}} & SIFT & 0.08 & 0.08 & 0.08 & 0.08 & 0.08 \\
    \textbf{(\%)} & RIFT2 & 0.57 & 0.28 & 0.26 & 0.20 & 0.31 \\
     & ReDFeat & \textbf{8.06} & 1.80 & 0.21 & 0.01 & 0.01 \\
     & RELF & 5.85 & 1.67 & 0.46 & 3.52 & 0.23 \\
     & XFeat & 2.18 & 1.07 & 0.36 & 0.01 & 0.00 \\
     & ReFR & 6.72 & \textbf{6.78} & \textbf{6.66} & \textbf{6.69} & \textbf{6.70} \\
     & XoFTR & - & - & - & - & - \\
    \bottomrule[1.2pt]
\end{tabular}
\end{table}

ReFR gave a similar performance trend 
on all three datasets. 
When the number of group orientations was set to 12, 
the QGOE scheme allows the extracted rotation equivariant features from rotated images by 
any angle to be equivalent to those from the rotated images by a certain degree from $-15^{\circ}$ to $15^{\circ}$. 
Thus, the ReFR-Net needed only to deal with 
the rotation within $[-15^\circ, 15^\circ]$ 
and the \thenoise noise caused by rotations, and hence 
gave an intriguing performance even for large rotation angles.

In ReFR, the ReM loss not only constrains the correspondent features 
across spectra to be close, but further enhances the features extracted from rotated 
images to be equivariant to that from non-rotated images on the basis of the ReFR-Net. 
Consequently, the performance of ReFR degraded slightly 
even at the boundaries of group orientations for large rotation angles  
(see \ref{subsubsec:loss}).

\subsection{Ablation Study}
\subsubsection{Network Architecture}

To validate the value of the rotation equivariant backbone,
we utilized regular group CNNs in the ReFR-Net,
and integrated 12-direction rotation augmentation.
It was trained with the ReM loss for 200 epochs
and was evaluated with the common pipeline in Section \ref{sec:experiment}.

\begin{figure}[htbp]
\centering
% 三张指标图 + 右侧共享图例（浅灰圆角框，右上角），横排一行
\includegraphics[width=0.145\textwidth]{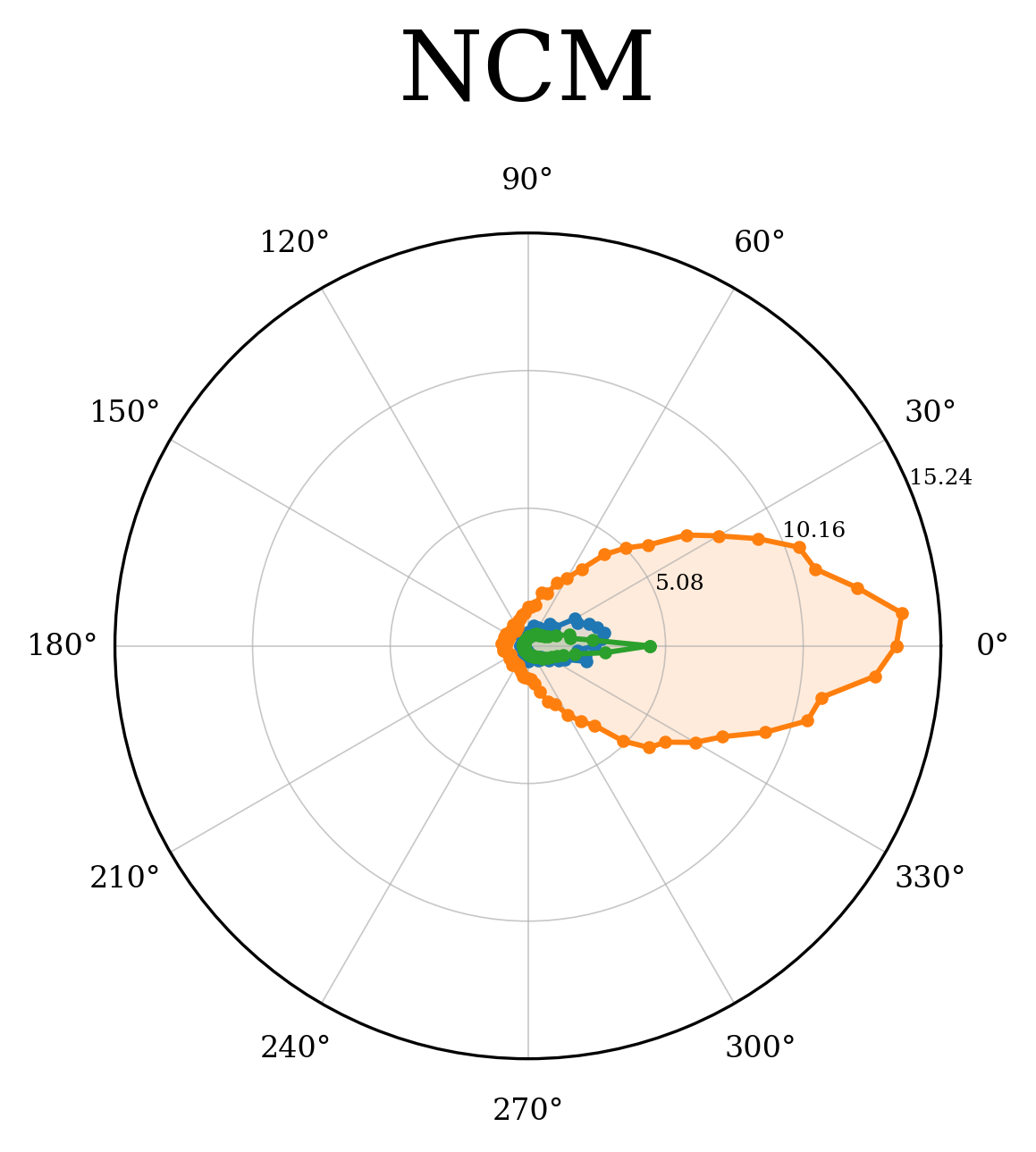} \includegraphics[width=0.145\textwidth]{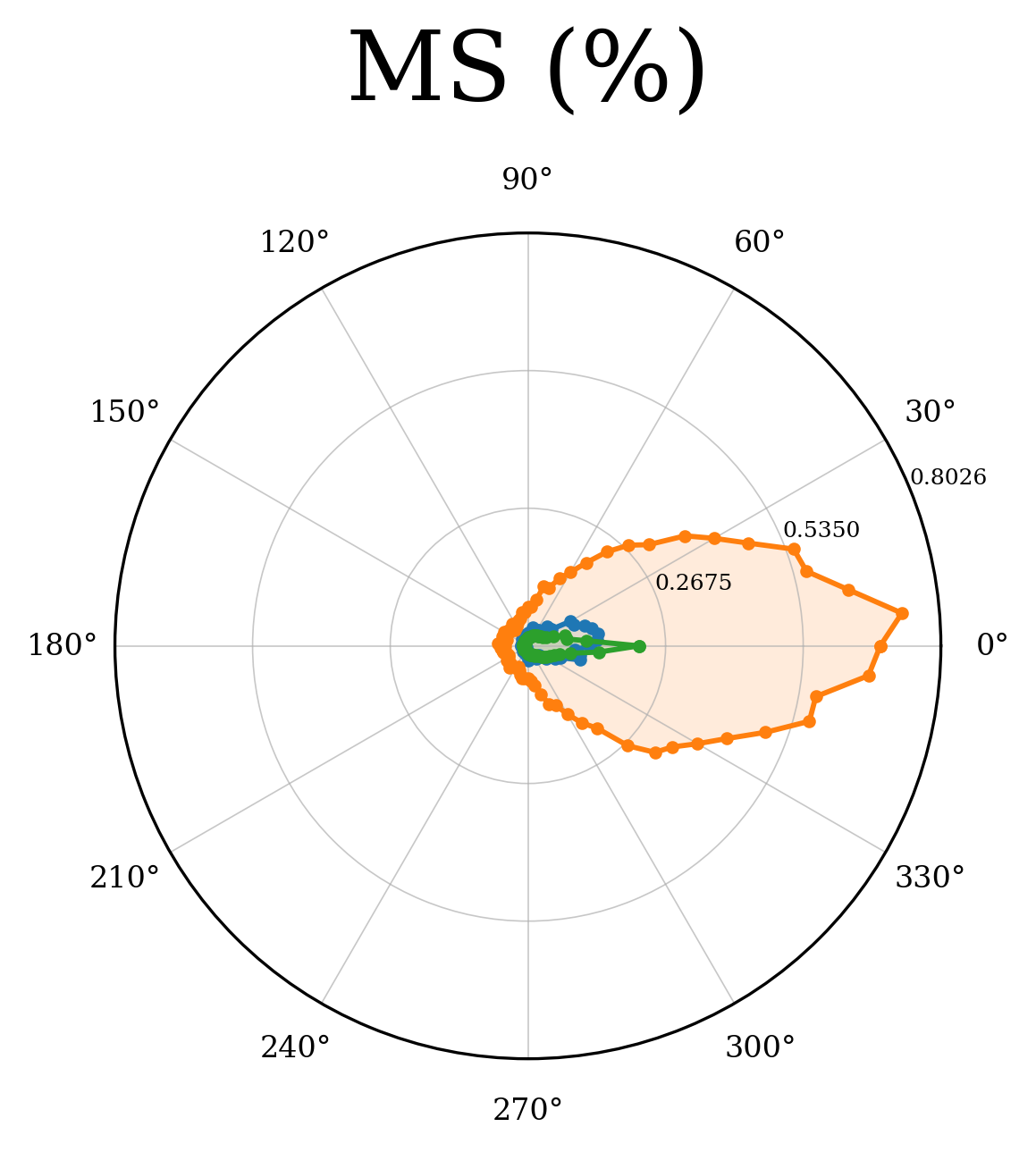} \includegraphics[width=0.145\textwidth]{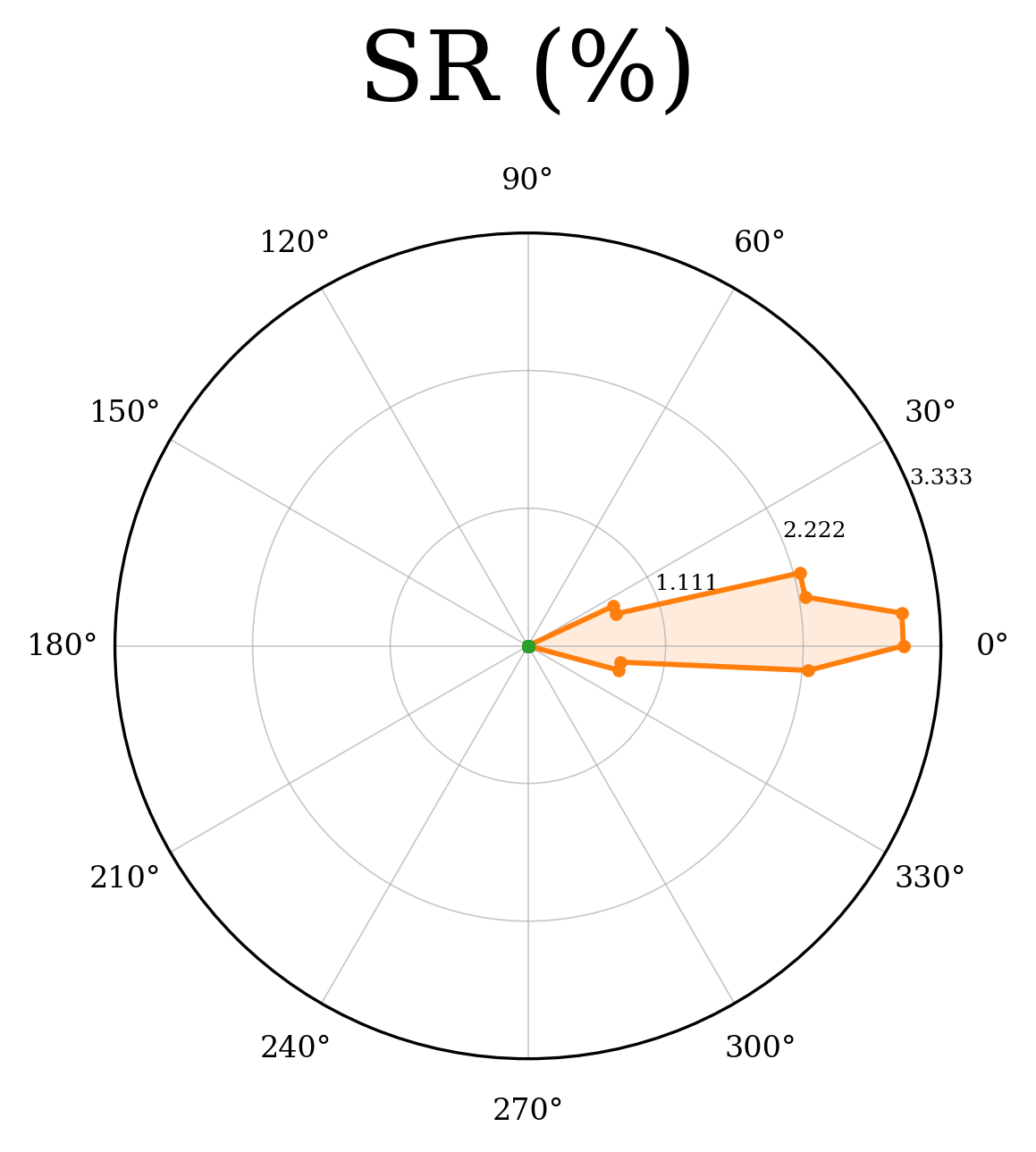} \raisebox{\dimexpr 0.145\textwidth - 0.2\baselineskip - \height}{\includegraphics[width=0.03\textwidth]{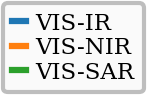}}
\caption{Ablation study on network architecture.}
\label{Fig.ablation_net}
\end{figure}

The result is shown in Fig. \ref{Fig.ablation_net}.
Although rotation augmentation can help CNN handle the augmented angles,
it may be unable to handle complex transformations.
In comparison, 
the proposed ReFR-Net with rotation equivariant backbone 
provided more correct matches for all rotations,
with only augmented rotation in
a small range being used in training.
% It showed that a better adaptability to rotation
% can be achieved by using group CNNs with rotation augmentation.
% However, the performance at rotations other than the augmented orientations was still far worse than 
% that using rotation equivariant networks.

\subsubsection{Loss Function}
\label{subsubsec:loss}
\begin{figure}[htbp]
\centering
% 单张 3×3 九宫格图（顶部列标题 NCM/MS/SR，左侧行标题 IR/NIR/SAR）
\includegraphics[width=\linewidth]{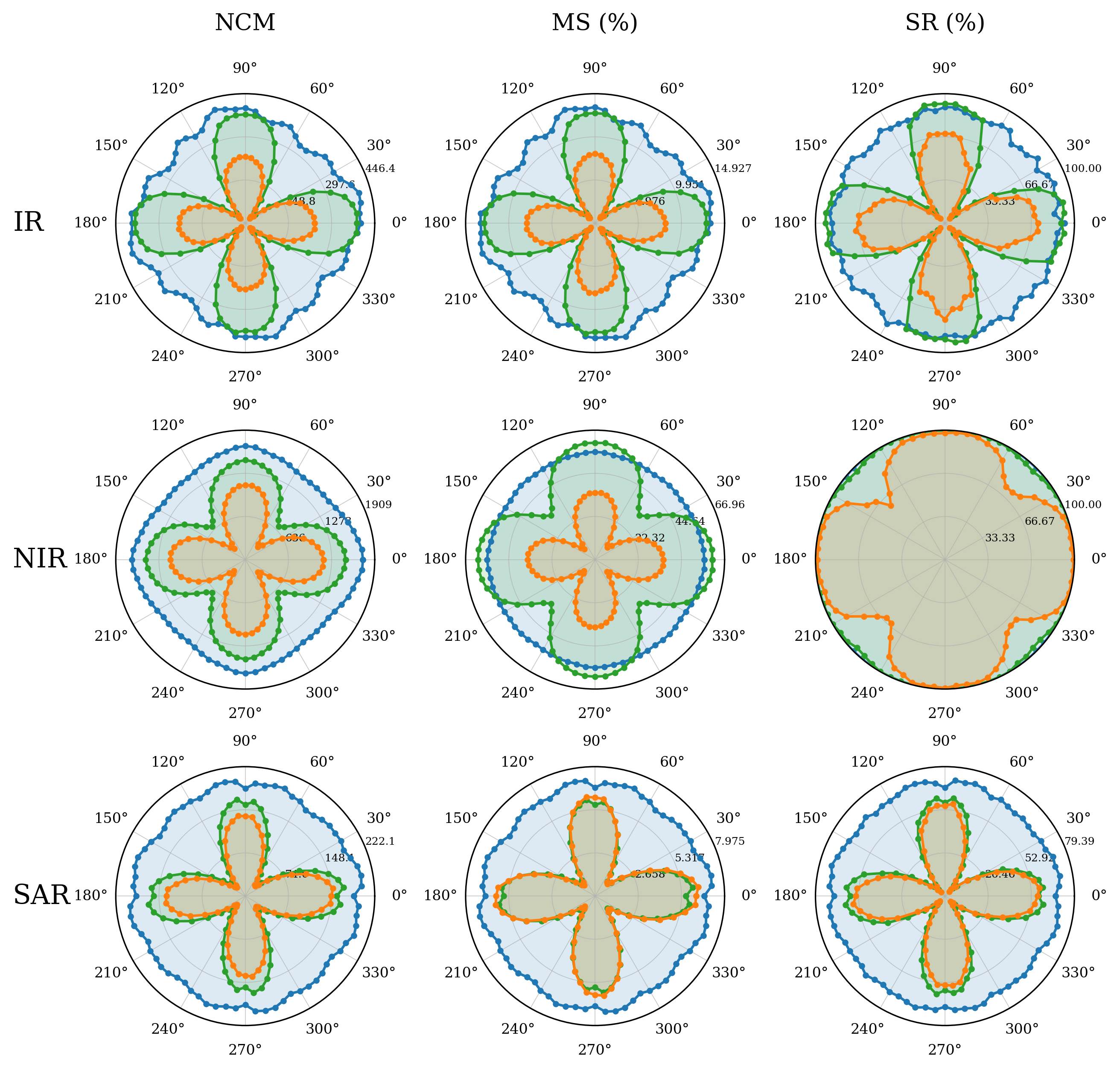}
\\
% 九图共享横排图例（height 控制，统一大小）
\includegraphics[height=0.0175\textheight]{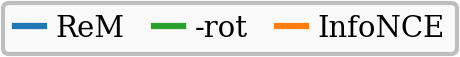}
\caption{Ablation study on loss functions.}
\label{Fig.ablation.loss}
\end{figure}

The ReM loss was constructed upon the FROD loss \cite{frod} by introducing 
a rotated image and putting separate constraints on individual group orientations. 
In order to test the value of the ReM loss, we took away the rotated image from it, 
resulting in a variant loss, the $\text{ReM}^{\text{-rot}}$ loss. 
Fig. \ref{Fig.ablation.loss} shows the results of the trained
ReFR-Net with the $\text{ReM}^{\text{-rot}}$ loss and the InfoNCE loss \cite{infonce}. 
The ReFR-Net trained with the $\text{ReM}^{\text{-rot}}$ loss 
achieved satisfying matching performance only 
when the rotation angles were $0^\circ$, $90^\circ$, $180^\circ$, and $270^\circ$. 
For these rotations, the \thenoise noise does not exist since the rotated pixels 
stay on the integer grids. 
For other rotation angles, the performance of $\text{ReM}^{\text{-rot}}$ decreased,
which verified the ability of the ReM loss to help the ReFR-Net to suppress the 
\thenoise noise for learning rotation equivariant features.
Similarly, the ReFR-Net trained with the InfoNCE loss 
achieved relatively good matching performance 
mainly around multiples of $90^\circ$, 
but generally produced fewer correct matches than that trained with the $\text{ReM}^{\text{-rot}}$ loss.
% The ReFR-Net trained with the InfoNCE loss built correct matches only around $0^{\circ}$ 
% since it could not help the ReFR-Net learn equivariant features from ``upright'' images. 

\subsubsection{QGOE}

To test the contribution of the QGOE scheme, 
we removed QGOE and coarsely estimated dominant orientations by simply utilizing individual descriptors. 
To test the contribution of the directional pooling scheme to the extraction of
repeatable keypoints, 
we further removed the directional pooling scheme.
The performance of aligning features with the ground-truth rotation
is also given as a reference.

\begin{figure}[htbp]
\centering
% 单张 3×3 九宫格图（顶部列标题 NCM/MS/SR，左侧行标题 IR/NIR/SAR）
\includegraphics[width=\linewidth]{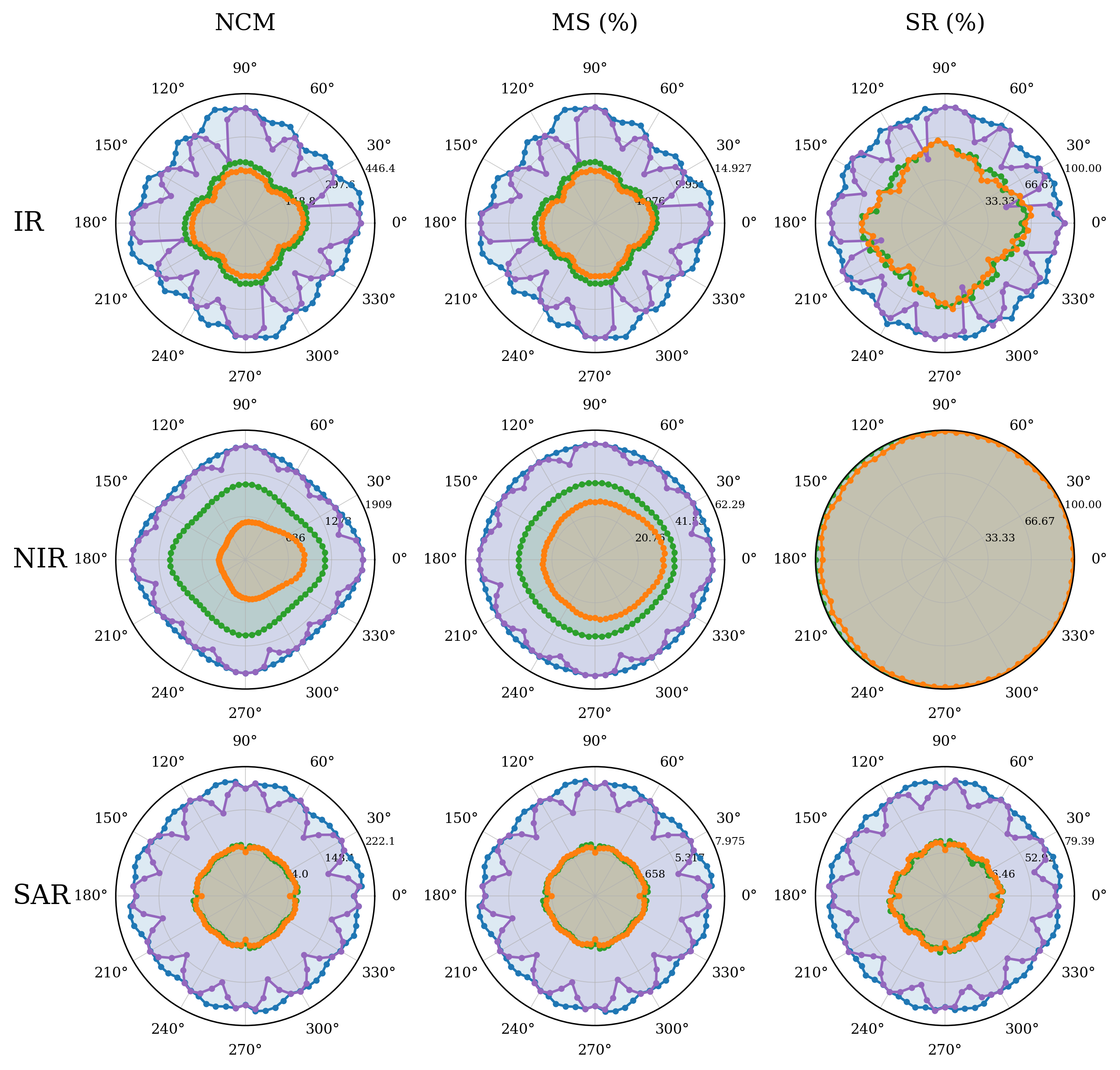}
\\
% 九图共享横排图例（height 控制，统一大小）
\includegraphics[height=0.0175\textheight]{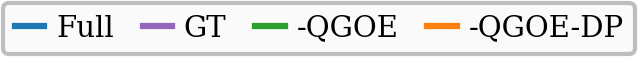}
\caption{Ablation study on QGOE.}
\label{Fig.comp_rerematch}
\end{figure}

Fig. \ref{Fig.comp_rerematch} shows the matching result.
With QGOE, the performance of ReFR increased significantly. 
The NCM was  
increased by over 80\% for all rotations on the VIS-IR and VIS-SAR datasets, 
and was increased by over 40\% on the VIS-NIR dataset. 
% {
% \color{green}
% As a small range of rotation change is also present in the origial transformations
% in the datasets, 
% in Fig. \ref{Fig.comp_rerematch}, aligning the descriptors with the ground-truth angle
% may not work best,
% and QGOE could effectively estimate 
% more proper orientations to cancel the shift caused by the composited rotation change,
% thus more correct correspondences could be established.
% }
% {
% \color{red}
Note, in Fig. \ref{Fig.comp_rerematch}, aligning the descriptors with the ground-truth shift
may not work best for the rotation angles close to the boundaries of 
group orientations. 
On the VIS-IR and VIS-NIR datasets, 
the average NCM built by QGOE even slightly outperformed the ground-truth orientations
for larger angles close to the boundaries of the group orientations. 
This can be explained by the fact that for these rotation angles, QGOE could
effectively estimate 
more proper orientations such that more correct correspondences could be established.
% }

\begin{figure}[htbp]
\centering
\includegraphics[width=0.32\textwidth]{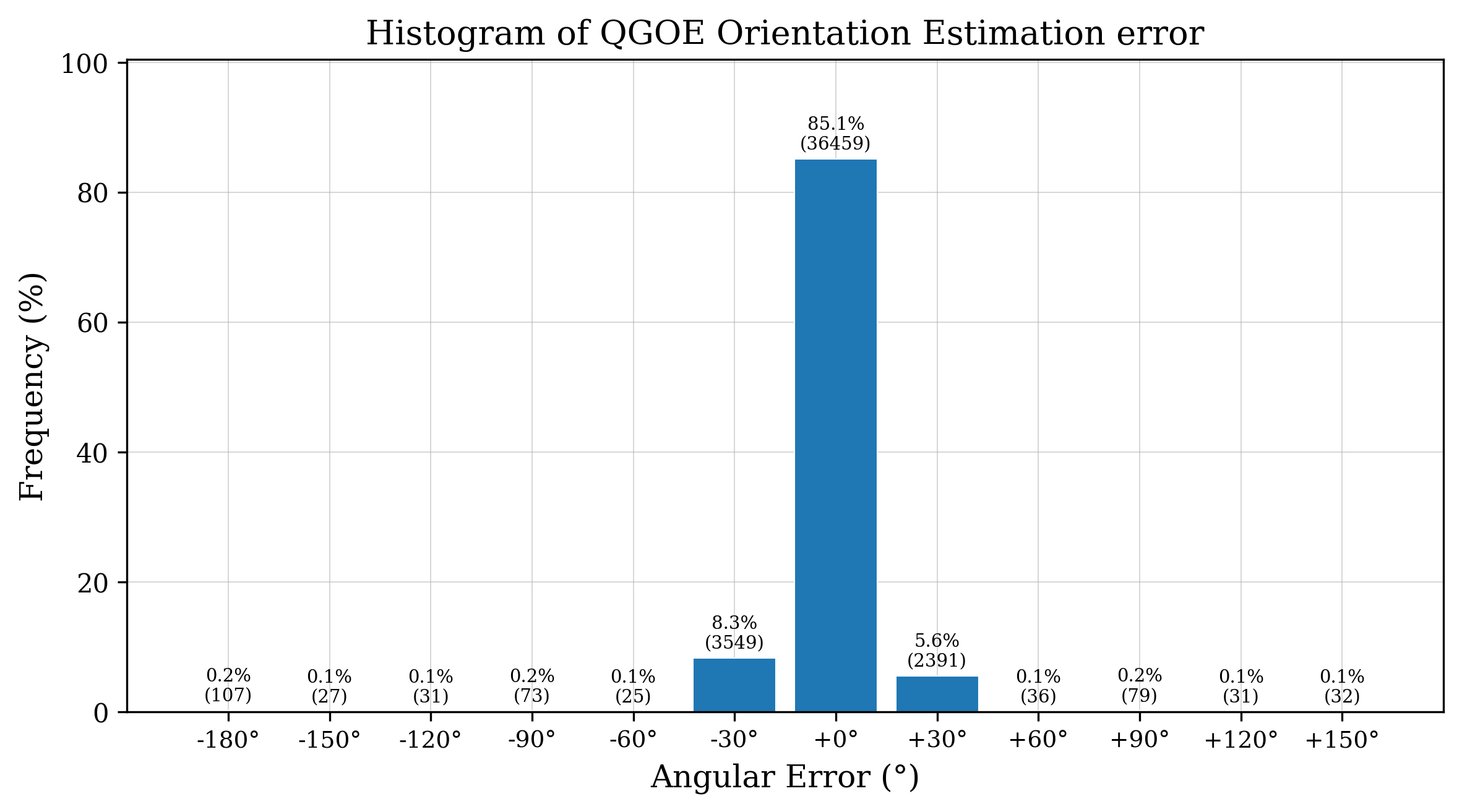}
\caption{Histogram of QGOE orientation estimation error ($N = 42840$).}
\label{Fig.qgoe_acc}
\end{figure}

To verify the effectiveness of QGOE, 
Fig. \ref{Fig.qgoe_acc} plots the histogram of the orientation estimation error 
between the discrete estimated value and the (continuous) ground-truth value
over all datasets and all rotation angles. 
The bin width is set to the quantization step,
$30^{\circ}$ as the estimated orientation takes 
$30^{\circ} \cdot i, i = 0, \ldots 11$.
Thus, the bin $(-15^\circ, 15^\circ)$ includes the image pairs for which 
the estimated errors can not be further reduced. 
In Fig. \ref{Fig.qgoe_acc}, 85.1\% of the estimation errors fell in it, 
indicating the high accuracy of the QGOE.
Note that, the errors are converted into $[-180^\circ, 180^\circ)$. 

% We further analyzed the small fraction of pairs falling into the adjacent bins 
% ($(\pm 30^\circ)$, 13.9\% of all pairs).
% Result shows that these are dominated by boundary cases: 
% for about 90.3\% of these off-by-one estimates, 
% the ground-truth rotation lies more than $10^\circ$ away from its nearest direction center, 
% i.e., within $5^\circ$ of the decision boundary between two neighboring quantization directions. 
% The adjacent-bin deviations therefore stem mainly from inherent quantization ambiguity for rotations 
% lying between two discrete orientations, 
% rather than from erroneous orientation estimation by QGOE.

Since the backpropagation from the keypoint detector to the backbone is disconnected, 
the directional pooling scheme does not contribute to the backbone. 
Consequently, the performance increase of it possibly arises from 
the increase of keypoint repeatability. 
On the VIS-IR and VIS-NIR datasets, 
more correct matches were established with the directional pooling scheme than without it 
in the coarse matching stage (without QGOE).
This showed that the keypoint detector effectively learned extracting keypoints 
with the sub-features representing the dominant orientations.
While the directional pooling consistently improved performances on other datasets,
it yielded basically unchanged performance on the VIS-SAR dataset.
% On the VIS-SAR dataset, the directional pooling improved the success rate, which 
% benefited the QGOE for accurate rotation estimation with a sufficient number of correct matches.

\section{Conclusion}

This paper proposed an approach, ReFR, to learning the feature representation 
invariant to both rotation and spectral change. 
It was composed of a joint detection and description architecture, ReFR-Net,
a rotation equivariance magnifying ReM loss, and a QGOE scheme. 
In the ReFR-Net, the E(2)-CNNs and spectrum specific adapters were employed to extract 
the features that were rotation equivariant and spectrum invariant; 
and the directional pooling was designed to robustly
detect repeatable keypoints under rotation.
The ReM loss further enhanced the rotation invariance of the learned features
by suppressing the \thenoise noise through the introduction of a rotated image. 
Then, the QGOE was designed to convert rotation equivariant features to be 
rotation invariant for constructing descriptors. 
The ReFR-Net, ReM loss, and QGOE together constructed the descriptors
which were rotation invariant and robust against spectral change. 
The proposed ReFR achieved state-of-the-art matching performance on
various multispectral datasets and significantly outperformed the comparing methods, especially 
for large rotation change. 

\textbf{Acknowledgement}. This research was funded by the National Natural Science Foundation of China, 
grant numbers 62071060, 62376034.

\bibliographystyle{IEEEtran}
\bibliography{reference}

\end{document}